\documentclass[10pt]{article} 
\usepackage[preprint]{tmlr}

\usepackage{amsmath,amsfonts,bm}

\def\eqref#1{equation~\ref{#1}}

\def\1{\bm{1}}

\def\ra{{\textnormal{a}}}

\def\rx{{\textnormal{x}}}

\def\rva{{\mathbf{a}}}

\def\erva{{\textnormal{a}}}

\def\ervx{{\textnormal{x}}}

\def\rmA{{\mathbf{A}}}

\def\vmu{{\bm{\mu}}}
\def\vtheta{{\bm{\theta}}}
\def\va{{\bm{a}}}

\def\ve{{\bm{e}}}

\def\vx{{\bm{x}}}

\def\eva{{a}}

\def\mA{{\bm{A}}}

\def\mH{{\bm{H}}}
\def\mI{{\bm{I}}}
\def\mJ{{\bm{J}}}

\def\mX{{\bm{X}}}

\def\mSigma{{\bm{\Sigma}}}

\DeclareMathAlphabet{\mathsfit}{\encodingdefault}{\sfdefault}{m}{sl}
\SetMathAlphabet{\mathsfit}{bold}{\encodingdefault}{\sfdefault}{bx}{n}
\newcommand{\tens}[1]{\bm{\mathsfit{#1}}}
\def\tA{{\tens{A}}}

\def\tX{{\tens{X}}}

\def\gG{{\mathcal{G}}}

\def\sA{{\mathbb{A}}}
\def\sB{{\mathbb{B}}}

\def\sS{{\mathbb{S}}}

\def\emA{{A}}

\newcommand{\etens}[1]{\mathsfit{#1}}

\def\etA{{\etens{A}}}

\newcommand{\E}{\mathbb{E}}

\newcommand{\R}{\mathbb{R}}

\newcommand{\KL}{D_{\mathrm{KL}}}
\newcommand{\Var}{\mathrm{Var}}

\newcommand{\Cov}{\mathrm{Cov}}

\newcommand{\normltwo}{L^2}
\newcommand{\normlp}{L^p}

\newcommand{\parents}{Pa} 

\usepackage[
  colorlinks=true,
  linkcolor=purple,
  citecolor=teal,
]{hyperref}
\usepackage{url}

\usepackage{comment} 
\usepackage{graphicx}
\usepackage{rotating}
\usepackage{wrapfig}
\usepackage{caption}

\usepackage{multirow}
\usepackage{booktabs}
\usepackage[table]{xcolor}
\usepackage[most]{tcolorbox}

\usepackage{array}
\newcolumntype{C}[1]{>{\centering\arraybackslash}p{#1}}

\usepackage[
  disable,
  color=orange!30,
  textsize=tiny
]{todonotes}

\usepackage{pgfplots}
\pgfplotsset{compat=1.18}

\newcommand{\iia}[1]{{\textcolor{black}{#1}}}
\usepackage{algorithm} 
\usepackage{algpseudocode}

\title{Confidence-Driven Incremental Modality Selection for \\ Efficient Inference with Large Multimodal Models}

\author{\name Md Ibrahim Ibne Alam \email mdibrahimibne.alam@yale.edu \\
      \addr Department of Electrical and Computer Engineering\\
      Yale University
      \AND
      \name Parikshit Ram \email Parikshit.Ram@ibm.com \\
      \addr International Business Machines Corporation
      \AND
            \name Koushik Kar \email koushik@ecse.rpi.edu \\
      \addr Department of Electrical, Computer and Systems Engineering \\ Rensselaer Polytechnic Institute
      \AND
            \name Horst Samulowitz \email samulowitz@us.ibm.com \\
      \addr International Business Machines Corporation
      }

\def\month{MM}  
\def\year{YYYY} 
\def\openreview{\url{https://openreview.net/forum?id=XXXX}} 

\begin{document}

\maketitle

\begin{abstract}
The performance of Large Multimodal Models (LMMs) remains inconsistent across data domains and model architectures, with no single model demonstrating clear superiority. Furthermore, the integration of modality-specific encoders (e.g., vision encoders) makes transformer-based multimodal models computationally expensive and prone to high inference latency. Interestingly, many LMMs exhibit strong performance even when operating solely on textual inputs, particularly in tasks where text carries substantial information. Motivated by this observation, we propose a cost-aware, incremental modality selection framework that adaptively determines when to incorporate higher-cost modalities. The approach begins with a low-cost input (text) and adds the costlier modality (the image) only when necessary. Central to our method is the use of model-derived next-token probabilities to assess prediction confidence: if the model is sufficiently confident using text alone, the prediction is accepted; otherwise, the image is incorporated to refine it. Across six classification datasets and five LMMs, a threshold learned from training data improves balanced accuracy over text+image input by 3.0\% on average while reducing inference cost by 26.3\%, with gains concentrated in datasets where the image adds little or hurts; in the remaining cases, the method falls back to using both modalities.
\end{abstract}

\section{Introduction}

Large multimodal models (LMMs) that jointly reason over text, images, and video have rapidly become the default backbone for tasks that were once the exclusive domain of unimodal large language models (LLMs). Vision-language models such as LLaVA \citep{liu2023llava} and Qwen2-VL \citep{wu2024qwen2vl} have demonstrated that grounding a language backbone in visual perception substantially widens the range of tasks a single model can perform, from open-ended visual question answering to document understanding and embodied reasoning. This progress has fueled adoption of LMMs across high-stakes domains, including autonomous driving \citep{tian2024drivevlm,cui2024survey}, robotics, and medical decision support, and has motivated a parallel push toward deploying these models on resource-constrained edge devices \citep{yao2025minicpmv}. The implicit premise behind nearly all of this work is that \emph{more modalities are better}: given the choice, a system should ingest every available input stream and let the model's fusion mechanism extract whatever signal is useful.

This premise, however, does not hold uniformly in practice. A growing body of evidence shows that additional modalities do not monotonically improve performance, and in several regimes they actively hurt it. Recent analyses of multimodal reasoning show that models can exhibit a pronounced imbalance across modalities, over-relying on one input stream even when a different, cheaper one would have sufficed or when the added stream introduces conflicting evidence \citep{wu2025modalimbalance}. Robustness studies on multimodal transformers similarly report that fusing an additional modality can degrade accuracy relative to a unimodal baseline when that modality is noisy, redundant, or misaligned with the task \citep{ma2022robust}, and the broader missing-modality literature confirms that no single fixed modality combination is uniformly optimal across datasets or samples \citep{zhang2024missingmodality}. In other words, for a meaningful fraction of real-world inputs, text alone already matches or exceeds full multimodal performance, and the vision or video stream is, from a purely predictive standpoint, unnecessary overhead.

That overhead is far from negligible. Vision and video encoders dominate the parameter count and inference cost of most contemporary LMMs, and tokenizing high-resolution images or video frames before they even reach the language backbone introduces substantial latency and memory pressure \citep{jin2024efficientmllm}. This cost is a first-order concern for the very deployment settings that motivate LMM adoption in the first place: real-time perception in autonomous vehicles \citep{yao2024calmmdrive}, on-device assistants, and large-scale inference pipelines that must serve millions of queries under strict latency and compute budgets \citep{zheng2025edgellm}. When the expensive modality does not improve -- or actively harms -- task performance, paying its full computational cost is a pure loss, both in latency and, for API-served models, in cost per query.

Existing research offers little help in deciding, on a per-query basis, whether the expensive modality is worth invoking at all. Work on multimodal fusion has focused on \emph{how} to combine modalities more effectively through early, late, or cross-attention fusion, and work on missing-modality robustness has focused on maintaining performance \emph{when} a modality happens to be unavailable \citep{zhang2024missingmodality}. Both lines of work implicitly assume that all modalities are already collected and that the only remaining question is how to fuse them internally; the decision of whether to acquire the costly modality in the first place is never exposed as a first-class choice. A separate line of research on adaptive computation -- early-exit decoding \citep{chen2024eellm,schuster2022calm}, dynamic-depth vision-language models \citep{tang2023multipleexiting}, and cost-aware model routing and cascades \citep{chen2023frugalgpt,ong2025routellm,ding2024hybridllm} -- has shown that confidence-driven, input-dependent computation can substantially reduce inference cost without sacrificing accuracy. Critically, however, this adaptivity has so far been applied along the axes of network depth, expert selection, or model choice, never along the \emph{modality} axis itself.

We argue that modality inclusion should be treated as an adaptive, cost-aware decision, exactly as depth or model choice already are. To this end, we propose a confidence-driven, incremental modality selection framework for LMM inference. Rather than feeding every available modality into the model by default, our approach starts with the cheapest input -- text -- and evaluates the model's confidence in its own prediction. Only when this confidence falls below a threshold does the framework incrementally acquire and incorporate the next, more expensive modality (e.g., image, then video), continuing until either confidence is sufficient or all modalities have been exhausted\footnote{In this paper, we instantiate the framework with two modalities, text and image.}. This turns modality selection into a sequential, per-sample decision rather than a fixed, dataset-level design choice, mirroring the way confidence-aware cascades already reduce cost in unimodal LLM serving \citep{chen2023frugalgpt} -- but applied to what is fed into the model rather than which model is used.

\iia{The proposed framework requires no retraining of the underlying LMM and can be layered on top of any model that exposes token-level output probabilities; we evaluate it on five open LMMs across six datasets. When data from the target domain is available, the threshold can be learned from it to further improve performance and save cost.}
Because it makes the cost-performance trade-off explicit and tunable, it directly benefits latency-critical, real-time systems such as \iia{disaster management decisions,}
large-scale multimodal inference pipelines that serve high query volumes, edge deployments with tight compute and energy budgets \citep{yao2025minicpmv,zheng2025edgellm}, and API-served LMMs where each additional modality directly translates into higher per-query monetary cost.

The remainder of this paper is organized as follows. Section~\ref{sec:related} reviews related work on multimodal fusion, modality-level robustness, and adaptive computation. Section~\ref{sec:motivation} presents the empirical motivation for incremental modality selection. Section~\ref{sec:Proposed_method} describes our framework, tests whether confidence predicts correctness, evaluates thresholding and its two-step variant, and reports results when training data is available to learn the threshold. Section~\ref{sec:conclusion} concludes. The appendix gives the experimental setup, prompts, and additional results.







\section{Related Work}
\label{sec:related}

\paragraph{Multimodal Fusion Architectures.}
The dominant paradigm for building LMMs couples a modality-specific encoder (e.g., a vision transformer) with a language backbone through some form of fusion: early fusion that concatenates modality tokens before the backbone, late fusion that combines modality-specific predictions, or cross-attention fusion that lets the language stream attend over visual features, as in LLaVA \citep{liu2023llava} and Qwen2-VL \citep{wu2024qwen2vl}. Subsequent work in this family has largely focused on making fusion more expressive -- higher input resolutions, better vision-language alignment, and more efficient encoders for on-device deployment \citep{yao2025minicpmv}. A defining assumption across this literature is that every available modality is collected and passed through the fusion mechanism; the object of study is \emph{how} modalities are combined, not \emph{whether} a given modality should be acquired for a given input in the first place. Consequently, these methods 
\iia{do not study the possibility of skipping} an expensive modality even when it is uninformative or harmful for a specific sample.

\paragraph{Modality Weighting, Gating, and Missing-Modality Robustness.}
A second line of work recognizes that not all modalities contribute equally and introduces mechanisms to weight or gate their contribution internally. Attention-based fusion implicitly performs soft modality weighting by learning to attend less to uninformative streams, and a substantial body of work targets robustness when a modality is missing at test time, using masked-token modeling, missing-aware prompts, or generative imputation of the absent stream \citep{zhang2024missingmodality,lee2023multimodalprompting}. Related analyses show that models are not always robust to which modality is fused, with performance sometimes degrading rather than improving when a second modality is added \citep{ma2022robust}, and that models can develop an over-reliance on one modality regardless of its actual reliability for the task at hand \citep{wu2025modalimbalance}. The key limitation of this entire family, for our purposes, is that the weighting or robustness mechanism operates \emph{inside} the model, after every modality has already been encoded and paid for computationally; the decision is soft and internal rather than a hard, pre-inference choice about which modalities to acquire at all. Our framework instead performs the selection \emph{before} the expensive encoder is invoked, so that unnecessary modalities never incur their computational cost.

\paragraph{Model and Inference Efficiency.}
Orthogonal to fusion design, a large body of work reduces the cost of the model itself through pruning, quantization, knowledge distillation, and architecturally efficient transformers, as summarized in recent surveys of efficient multimodal LLMs \citep{jin2024efficientmllm} and edge-oriented LLM serving \citep{zheng2025edgellm}. These techniques compress or accelerate a fixed computational graph and are complementary to our approach: they reduce the cost of processing whichever modalities are supplied, whereas our framework reduces the number of modalities that need to be processed in the first place. The two directions are complementary rather than competing: model compression reduces the cost of each modality's encoder, while our framework reduces how many encoders are invoked in the first place. Combining them compounds the savings, since even a compressed vision encoder costs more to run than to skip.

\paragraph{Adaptive and Confidence-Driven Computation.}
Closest in spirit to our approach is the literature on adaptive, input-dependent computation. Early-exit methods allow a model to halt computation at an intermediate layer once a confidence criterion is met, both for text-only LLMs \citep{chen2024eellm,schuster2022calm} and, more relevantly, for unified vision-language models that learn to exit at different depths depending on task difficulty \citep{tang2023multipleexiting}. Mixture-of-experts architectures similarly route each input to a subset of experts to reduce per-token compute \citep{fedus2022switch}, and speculative and layer-skipping decoding schemes trade a small accuracy risk for latency reduction \citep{elhoushi2024layerskip}. At the level of an entire model call rather than a single forward pass, cost-aware LLM cascades and routers -- FrugalGPT \citep{chen2023frugalgpt}, HybridLLM \citep{ding2024hybridllm}, and RouteLLM \citep{ong2025routellm} -- start with a cheap model and escalate to a more expensive one only when the cheap model's confidence is insufficient, closely paralleling the incremental philosophy we adopt. All of these methods, however, adapt computation along the axis of network depth, expert selection, or which \emph{model} to call; none of them adapts along the axis of which \emph{modality} to acquire. Confidence-aware multimodal systems in applied domains such as autonomous driving \citep{yao2024calmmdrive} likewise use model confidence to gate downstream decisions, but do not use it to decide whether the vision modality should have been invoked at all.


To the best of our knowledge, no prior work jointly uses model confidence to make a pre-inference, per-sample decision about which modalities to acquire, explicitly optimizing the resulting cost-performance trade-off. Our incremental modality selection framework fills this gap by extending confidence-driven adaptive computation, previously confined to depth, experts, and model choice, to the modality dimension itself.

\section{Motivation}
\label{sec:motivation}

In this section, we discuss the key motivations behind our proposed solution. First, we show that multi-modal inputs can introduce redundancy, with a single modality (or subset of modalities) sometimes outperforming all modalities. We then highlight the significant inference cost differences across modalities, particularly between expensive modalities such as images (and video) and cheaper ones such as text (and audio). Next, we show that the best modality is input-dependent, with no single modality consistently performing best across all samples. Finally, we examine the cost–performance trade-off and show how identifying when cheaper modalities are sufficient can reduce inference cost and latency while maintaining good performance.

\paragraph{Multi-Modal Input: Not Always Best.}


\begin{figure}[t]
    \centering
    \includegraphics[width=0.9\linewidth]{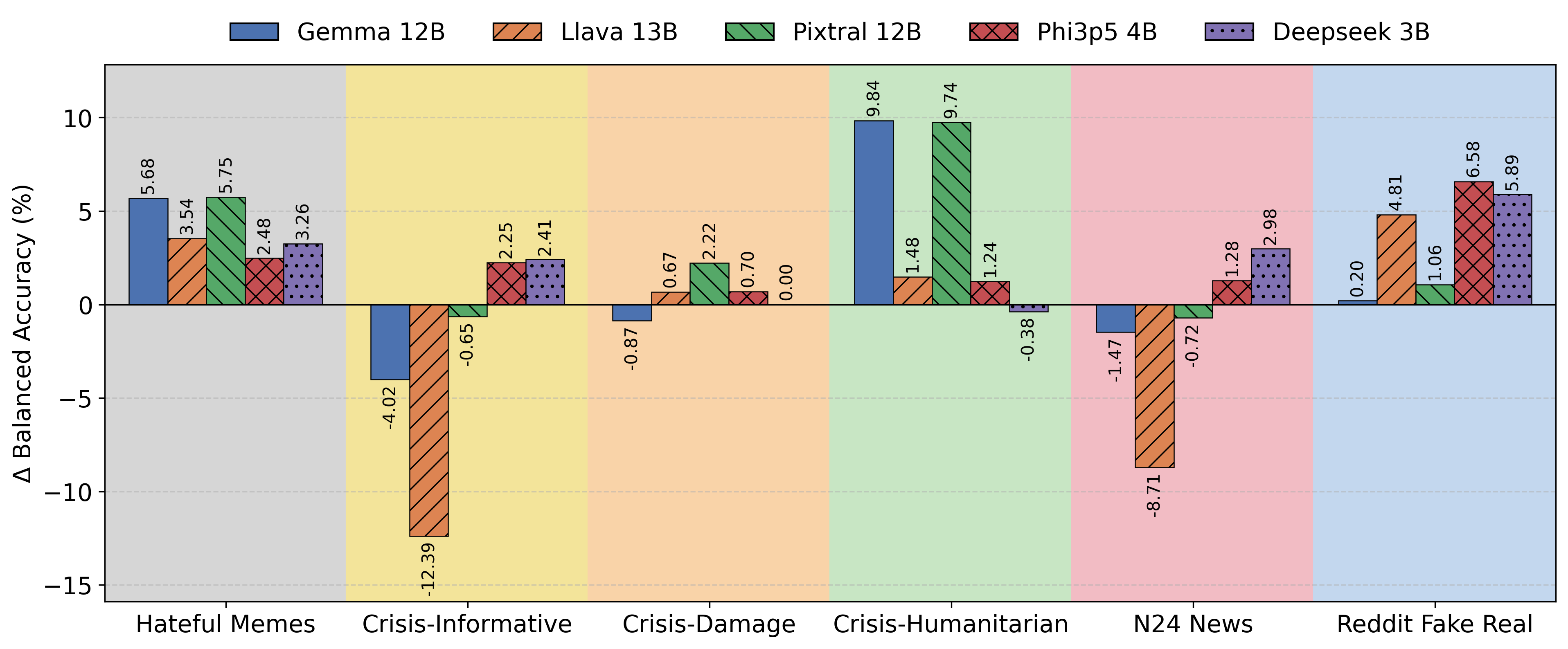}
    \caption{Performance changes (in terms of difference or $\Delta\%$ in balanced accuracy) from using only the Text modality to using Both modalities (in these cases, Text+Image); positive values denote improvement while negative values record degradation. 
    Contrary to expectations, the results indicate that using both modalities (and incurring the corresponding higher inference cost; see Table~\ref{tab:comparison_infrnce_time}) do not always lead to performance improvements, and the behaviour is also not dataset or model specific. For example, all models show significant improvement on the Hateful Memes dataset, fewer models show any improvement on Crisis-Informative and N24 News datasets. Whether there is any improvement, and the magnitude of the improvements can also vary. As another example, Phi3.5(4B) shows no degradation in any of the cases, its improvements are generally lower than other models when they do show improvements.
    }
    \label{fig:perf_text_onl_to_both}
\end{figure}

We begin by showing that combining all available modalities is not always optimal: a single modality can sometimes outperform the full multi-modal input, revealing redundancy (or even conflict) between modalities. To establish this empirically, we first look at a simple reference point: how much does performance change, on average, when the image modality is added to text modality, with no selective mechanism at all? 
Fig.~\ref{fig:perf_text_onl_to_both} reports the relative improvement in balanced accuracy when moving from text-only to text+image input, for five models across six datasets \citep{kiela2020hateful, crisis_data, wang2022n24news, nakamura2020fakeddit}; see Appendix~\ref{appndx:setup} for the experimental setup. A detailed breakdown for two of these models, Gemma 12B and Pixtral 12B, including the underlying balanced accuracy values, is provided in Table~\ref{tab:perf_comparison_b_acc} (Appendix~\ref{appndx:baselines}).

The results are mixed and model-dependent. On Hateful Memes, Crisis-Humanitarian, and Reddit Fake/Real, adding the image improves performance for every model we tested, with gains as high as 9.84\% (Gemma on Crisis-Humanitarian) and 9.74\% (Pixtral on Crisis-Humanitarian). On the remaining three datasets — Crisis-Informative, Crisis-Damage, and N24 News — the picture is far less consistent: several models see performance deteriorate when the image is added (e.g., Llava loses 12.39\% on Crisis-Informative and 8.71\% on N24 News), while others see small gains. Crisis-Damage stands out further still: balanced accuracy for both input configurations sits barely above the random-guess baseline of 33.33\% (Table~\ref{tab:dataset_info}, Appendix~\ref{appndx:setup}) across models, suggesting the dataset itself may be too noisy or ambiguously labeled for either modality to provide much signal, regardless of whether the image is included.

No single dataset behaves uniformly across all five models, and no single model behaves uniformly across all six datasets. Two observations follow. First, no single input configuration, text-only or text-plus-image, dominates across datasets or models; the best choice is dataset- and even model-dependent. Second, and consequently, defaulting to the full multimodal input on every query is not a free win: on half of the datasets considered here, doing so is as likely to hurt performance as to help it, depending on which model is deployed (latency is a separate cost, which we discuss in the next section).

\emph{Remarks:} i) a single modality can match or even surpass full multimodal performance in terms of predictive accuracy; and ii) the inclusion of visual modalities may, in certain contexts, introduce noise or conflicting signals that degrade prediction quality, and whether this occurs is not always consistent across models.

\paragraph{Cost of Modalities.}
\label{subsec:mode_cost}
The preceding discussion showed that text-only input frequently matches or surpasses full multimodal performance across a range of real-world datasets. We now turn to a complementary dimension of cost: inference latency. Table~\ref{tab:comparison_infrnce_time} reports the ratio of inference time under combined text-image input to text-only input, across six datasets and multiple LMMs (see caption for a detailed breakdown). Across every model-dataset combination tested, multimodal inference is substantially more expensive than its text-only counterpart, with Pixtral 12B showing the most extreme overhead.

This latency gap is likely attributable to processing the visual input, i.e., encoding the image and prefilling the additional visual tokens in the language backbone, which must process and tokenize visual inputs before they are passed to the language model backbone. Consequently, when the vision encoder constitutes a non-negligible fraction of the overall model size -- as is the case for most current LMMs -- the inclusion of image or video modalities introduces significant computational overhead, irrespective of whether the visual signal improves task performance. Combined with the accuracy results of the previous section, this establishes the central tension our framework targets: the image modality is often paid for at a substantial latency premium while providing little to no accuracy benefit, as the table's example with Pixtral on Crisis-Informative illustrates.

\begin{table}[t]
\centering
\caption{Ratio of the inference time with Both modalities to the inference time with Text only with the same model and compute resources; higher values indicate the higher cost of using both modalities. As with the performance difference (Fig.~\ref{fig:perf_text_onl_to_both}), this additional inference cost for both modalities vary across models and datasets. However, we can see that the Pixtral(12B) model has a larger ratio (3-21$\times$) in general than the rest, with the Phi3.5(4B) model being the next largest (4-8$\times$); the rest three models all have similar ratios (1.5-5$\times$). These results indicate that the additional modality does incur significant costs, and when coupled with the results in Fig~\ref{fig:perf_text_onl_to_both}, indicate that the additional cost does not always come with performance gains. As an example, the almost $14\times$ cost of multimodal inference with Pixtral(12B) on Crisis-Informative comes with a small performance {\bf degradation} of $0.65\%$. The values are color coded, values below 3 are not colored, 3-5 are \colorbox{red!8}{very light red}, 5 - 10 are \colorbox{red!20}{light red}, and values above 10 are \colorbox{red!35}{red}.}
\label{tab:comparison_infrnce_time}
\footnotesize
\begin{tabular}{lccccc}
\toprule
Dataset\textbackslash Model & Gemma 12B & Llava 13B & Pixtral 12B & Phi3.5 4B & Deepseek 3B \\
\midrule
Hateful Memes         & \cellcolor{red!8}3.31 & \cellcolor{red!8}4.60 & \cellcolor{red!20}8.71 & \cellcolor{red!8}4.24 & 2.19 \\
Crisis-Informative    & \cellcolor{red!8}4.68 & \cellcolor{red!8}4.90 & \cellcolor{red!35}13.85 & \cellcolor{red!20}7.1 & \cellcolor{red!8}3.51 \\
Crisis-Damage         & \cellcolor{red!8}4.74 & \cellcolor{red!8}4.77 & \cellcolor{red!35}21.09 & \cellcolor{red!20}7.88 & \cellcolor{red!8}3.39 \\
Crisis-Humanitarian   & \cellcolor{red!8}4.17 & \cellcolor{red!8}3.12 & \cellcolor{red!35}13.16 & \cellcolor{red!20}7.10 & \cellcolor{red!8}3.42 \\
N24 News              & 1.48 & 2.62 & \cellcolor{red!20}8.46 & \cellcolor{red!8}4.27 & 2.78 \\
Reddit Fake Real      & \cellcolor{red!8}3.64 & \cellcolor{red!8}4.93 & \cellcolor{red!8}3.91 & \cellcolor{red!20}5.74 & 1.94 \\
\bottomrule
\end{tabular}
\end{table}

\paragraph{Dataset Level vs Sample Level.}

The results so far were aggregated at the dataset level, but the optimal modality is not fixed even within a single dataset, i.e., it varies from sample to sample. Table~\ref{tab:conf_matrix} illustrates this at the level of individual prediction switches for Hateful Memes, while Table~\ref{tab:sample_wise_decision} quantifies the resulting consequence at the accuracy level via an oracle upper bound (see captions for details). Together, the two tables show that text and image each recover a substantial, non-overlapping set of samples the other gets wrong, and that the resulting oracle-vs-best-fixed-modality gap is the ceiling on what any fixed, dataset-level modality policy can achieve -- motivating sample-adaptive modality selection.

\begin{table}[t]
\centering
\begin{minipage}{0.5\textwidth}
\centering
\footnotesize
\caption{Per-modality accuracy alongside an oracle upper bound that selects the best-performing modality for each individual sample. The oracle outperforms the best fixed modality by roughly 8.5\% on Hateful Memes and Crisis-Damage, and by over 20\% on Crisis-Humanitarian, indicating substantial headroom beyond any single fixed modality choice.}
\begin{tabular}{p{2cm}cccc}
\hline
\textbf{Dataset} & \textbf{Text} & \textbf{Image} & \textbf{Text+Image} & \textbf{Oracle} \\
\hline
Hateful Memes         & 70.2 & 72.4 & 73.6 & 82.1 \\
Crisis Damage         & 30.0 & 65.7 & 63.3 & 74.2 \\
Crisis Hum...   & 32.1 & 31.9 & 34.8 & 55.3 \\
\hline
\end{tabular}
\label{tab:sample_wise_decision}
\end{minipage}%
\hfill
\begin{minipage}{0.48\textwidth}
\centering
\footnotesize
\caption{Confusion matrix across modalities for Hateful Memes (1000 samples). Each (row, column) entry counts how many incorrect predictions under the row modality become correct when switching to the column modality (reverse breakage not shown). Image-to-text switches correct 115 samples vs.\ 71 for text-to-image, showing each modality recovers largely non-overlapping samples the other misses.}
\begin{tabular}{lccc}
\hline
 & \textbf{Text} & \textbf{Image} & \textbf{Both} \\
\hline
\textbf{Text}  & 0   & 71 & 81 \\
\textbf{Image} & 115 & 0  & 57 \\
\textbf{Both}  & 87  & 19 & 0  \\
\hline
\end{tabular}
\label{tab:conf_matrix}
\end{minipage}
\end{table}

\paragraph{Cost vs Performance Trade off.}
The observations above motivate the following problem: \textit{given that high-cost modalities do not always improve performance, find a cost-effective inference strategy that achieves near-optimal accuracy with minimal computational overhead.} As shown above, no fixed modality choice is safe to hard-code across datasets or even across samples within a dataset, so the decision must be made per sample rather than per deployment.
This raises a natural question: what signal, available before the expensive modality is invoked, can indicate whether the cheap modality already suffices? We argue that the model's own confidence in its text-only prediction is exactly such a signal: low confidence suggests additional evidence is warranted, while high confidence suggests further modalities are unlikely to change the outcome. The next section introduces our incremental modality selection framework, which operationalizes this idea by invoking richer modalities only when confidence falls below a threshold.

\section{Proposed Method}
\label{sec:Proposed_method}

\begin{wrapfigure}{r}{0.66\textwidth}
\vspace{-25pt}
\begin{minipage}{0.62\textwidth}
\begin{algorithm}[H]
\caption{Incremental Modality Selection}
\label{alg:incremental}
\footnotesize
\begin{algorithmic}[1]
\Require Text input $T$, image input $I$, model $M$, confidence threshold $\tau$
\Ensure Final predicted label $y$
\State $(y_T, c_T) \gets \textsc{Infer}(M, T)$ \Comment{text-only prediction, confidence}
\If{$c_T > \tau$}
    \State \Return $y_T$ \Comment{accept text-only prediction}
\Else
    \State $(y_B, c_B) \gets \textsc{Infer}(M, T \cup I)$ \Comment{text+image prediction, confidence}
    \State \Return $y_B$ \Comment{returned regardless of $c_B$}
\EndIf
\end{algorithmic}
\end{algorithm}
\end{minipage}
\vspace{-2pt}
\end{wrapfigure}
\subsection{Framework}
\label{sec:framework}
Building on the observations above, we propose a confidence-based framework for adaptive modality selection. The core idea is to treat modality inclusion as a multi-step process and make per-sample decision rather than a fixed input configuration: inference begins with the lower-cost text-only input, and the more expensive image modality is added only when needed.
Concretely, after the text-only inference step, we analyze the next-token probability distribution over the candidate answer tokens produced by the LMM to gauge the model's confidence -- 
\iia{for example, using the top token's probability, or the margin between the top two token probabilities.}
A peaked distribution, or a large margin, indicates a certain prediction, while a flat distribution or a narrow margin indicates ambiguity\footnote{Results supporting this claim is discussed in Section \ref{sec_conf_dist_perf}.}. This confidence score (say $c_T$) is compared against a predefined threshold ($\tau$). If the confidence exceeds the threshold ($c_T > \tau$), the text-only prediction ($y_T$) is accepted; otherwise, the model is queried once more with text and image together as input, with this second prediction ($y_B$) is returned as the final answer regardless of its own confidence ($c_B$)\footnote{This method can be further tuned by taking decision depending on $c_T$ and $c_B$, which is discussed in \ref{sec_2step}}.
This design directly targets the latency-accuracy trade-off identified in the preceding analysis: the costly vision encoder is invoked only for the subset of samples where the text-only signal is insufficient, rather than unconditionally for every input.


\paragraph{Algorithm Description.} Algorithm~\ref{alg:incremental} formalizes this procedure. Given text input $T$, image input $I$, and confidence threshold $\tau$, the model is first queried on $T$ alone to obtain a prediction $y_T$ and confidence score $c_T$; if $c_T > \tau$, $y_T$ is returned directly. The confidence function $\textsc{Conf}(\cdot)$, implicit in $\textsc{Infer}$, is left generic here, since it can be instantiated in different ways from the next-token probability distribution: we consider both the top-token probability and the margin gap between the top two token probabilities as concrete instantiations\iia{,  elaborated further in}
Section~\ref{sec_conf_dist_perf}. If $c_T \leq \tau$, the model is queried once more on $T \cup I$ to obtain $y_B$ and $c_B$, and $y_B$ is returned as the final answer regardless of $c_B$. Section~\ref{sec_2step} extends this procedure to a two-step decision that uses both $c_T$ and $c_B$ to arbitrate between $y_T$ and $y_B$ when they disagree, rather than always deferring to $y_B$.

\paragraph{Prompting Strategy.}
\label{subsec:prompting}
We do not focus on prompt engineering in this work; the same prompt template\footnote{Some models accept input prompts in a slightly different format, requiring minor adjustments, but the underlying query always remained the same.} is used across datasets and models. We have observed that prompt phrasing does affect performance, and that with dedicated prompt engineering, better results than our default format could likely be obtained for individual dataset-model pairs. However, our goal is not to optimize prompts but to isolate the gains attributable to the incremental modality selection framework of Section~\ref{sec:framework}; using a single, fixed prompt format across all conditions keeps this comparison clean. A more consequential design choice is that every prompt asks the model to answer with a single
token representing the class label, rather than a free-form or multi-token response. This is tied directly to how we compute confidence: our framework reads confidence off the next-token probability distribution at the decoding step where the answer is produced, which is only directly comparable across classes when each class is exactly one token. Multi-token labels would instead require aggregating per-token probabilities, penalizing longer labels regardless of how certain the model actually is. Constraining each class to a single token avoids this length-normalization problem, yielding a confidence score that is simply the softmax probability on that token from a single forward pass. Additional details on 
prompt templates 
are provided in Appendix~\ref{appndx:prompts}.

\subsection{Confidence vs Accuracy}
\label{sec_conf_dist_perf}

\begin{figure}[t]
\centering
\includegraphics[width=0.85\linewidth]{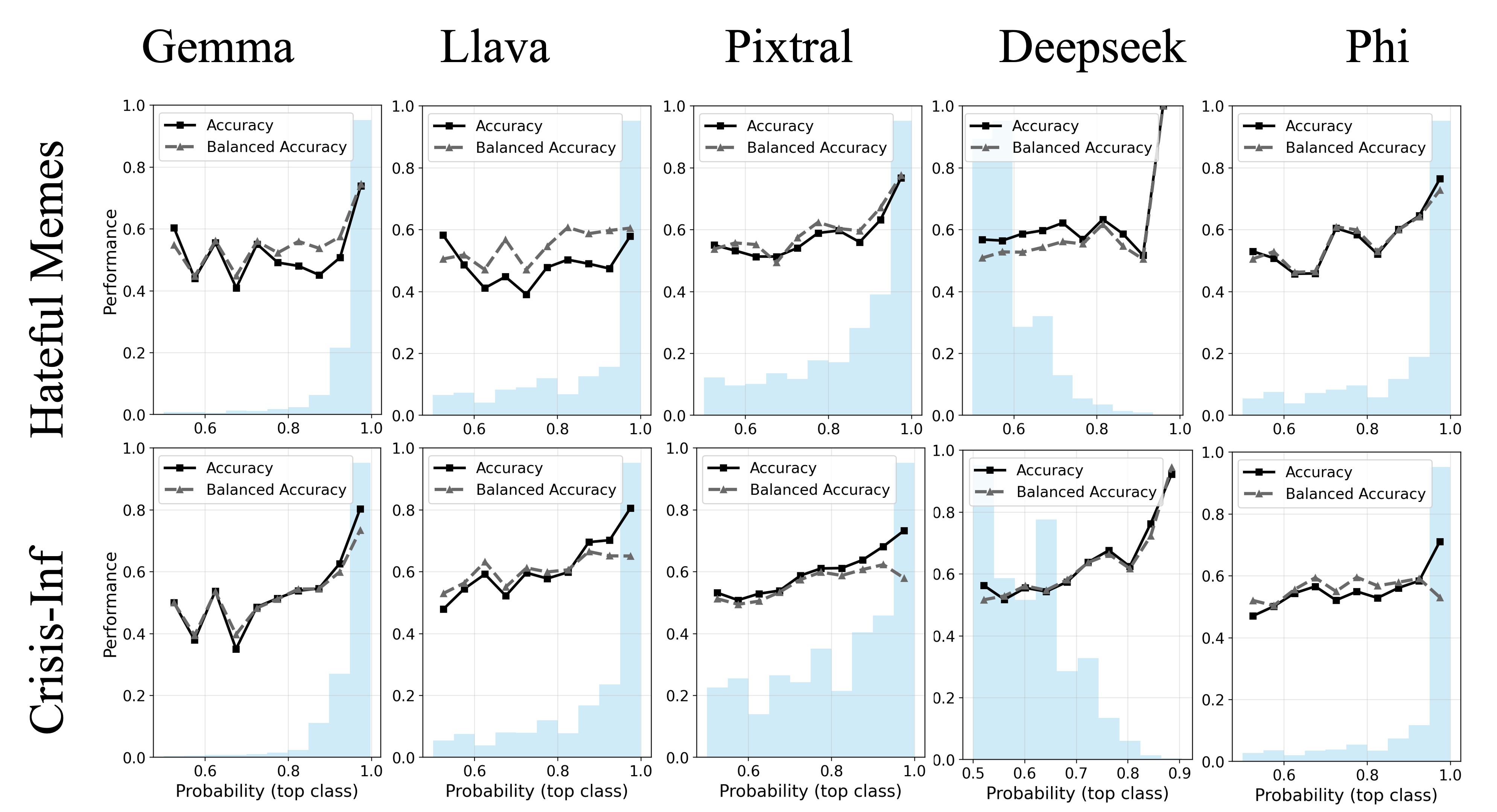}
\vspace{-5pt}
\caption{Accuracy and balanced accuracy as a function of model confidence (probability of top class), for five VLMs with text-only input from Hateful Memes and Crisis-Informative. Results with all 30 model-dataset combinations (six datasets, five VLMs) are in Appendix (Fig. \ref{fig:perf_confidence_bin}). The x-axis bins predictions into equal-sized probability (confidence) ranges; for each bin, we report the accuracy and balanced accuracy of predictions falling within that bin. An upward trend indicates that higher-confidence predictions are more likely to be correct. \iia{Each plot also shows the histogram of the confidence of the predicted answers, i.e., how many samples fall into each confidence bin. The shape of this distribution differs considerably across models and datasets: for most models, the samples concentrate near a confidence of 1.0, whereas Deepseek's confidences are spread over a much wider range.} }
\label{fig:perf_confidence_bin_2rows}
\end{figure}

As outlined in Section~\ref{sec:framework}, our framework relies on the next-token probability distribution to gauge confidence: a sharply peaked distribution around one token indicates that the model is confident in its answer. We hypothesize that higher confidence correlates with a higher probability of the answer being correct -- a cheap heuristic that, if valid, can be exploited for significant efficiency gains.
To test this hypothesis, we perform inference on all samples across six datasets: Hateful Memes, Crisis-Informative, Crisis-Damage, Crisis-Humanitarian, N24 News, and Reddit Fake/Real, using five vision-language models (VLMs) spanning different families and sizes: Gemma-3-12b-it, Llava-1.5-13b-hf, Pixtral 12B, Deepseek-VL2-tiny, and Phi-3.5-vision-instruct.

Using the prompting method described in Section~\ref{subsec:prompting}, each inference yields a probability distribution over the candidate answer tokens. For every sample, we take the maximum-probability token (the model's answer) and assign it to one of several equal-width bins spanning the range from the minimum to the maximum observed probability. Within each bin, we then compute accuracy and balanced accuracy by comparing the binned answers against the ground truth. Fig.~\ref{fig:perf_confidence_bin_2rows} reports the resulting accuracy and balanced accuracy curves for five VLMs with text only input from Hateful Memes and Crisis-Informative dataset (results for all 30 model-dataset combinations are given in Fig. \ref{fig:perf_confidence_bin}, Appendix~\ref{appndx:conf_vs_acc}). In most cases, both metrics trend upward from left to right, i.e., samples for which the model was more confident are answered more accurately -- consistent with our hypothesis.

More precisely, accuracy shows an upward trend in 29 of the 30 cases, and balanced accuracy in 22 of the 30. The exceptions are concentrated in two datasets: on Crisis-Damage, balanced accuracy does not follow a clear monotonic trend; on Reddit Fake/Real, the trend is present but nearly flat; and for Crisis-Informative, Phi's balanced accuracy dips slightly at the highest-confidence bin. Both anomalous datasets are ones where the models simply perform poorly overall -- balanced accuracy for both text-only and text+image input remains close to the random-guess baseline across models ($33\%$ for Crisis-Damage's three imbalanced classes, $55$--$60\%$ for Reddit Fake/Real's $50\%$ baseline) -- suggesting these deviations reflect weak overall task performance and uninformative confidence scores, rather than evidence against the underlying premise that confidence predicts correctness.

We additionally perform a similar analysis using the margin gap (results in Fig. \ref{fig:perf_margin_bin}, Appendix~\ref{appndx:conf_vs_acc}), i.e., the difference between the top two token probabilities, in place of the top-token confidence score for binning. These results follow a broadly similar trend, though somewhat noisier: accuracy shows an upward trend in 26 of the 30 cases, and balanced accuracy in 20 of the 30. We attribute this added noise mainly to a more diverse distribution of samples across bins compared to the confidence-based binning.

\begin{figure}[t]
\centering
\includegraphics[width=0.85\linewidth]{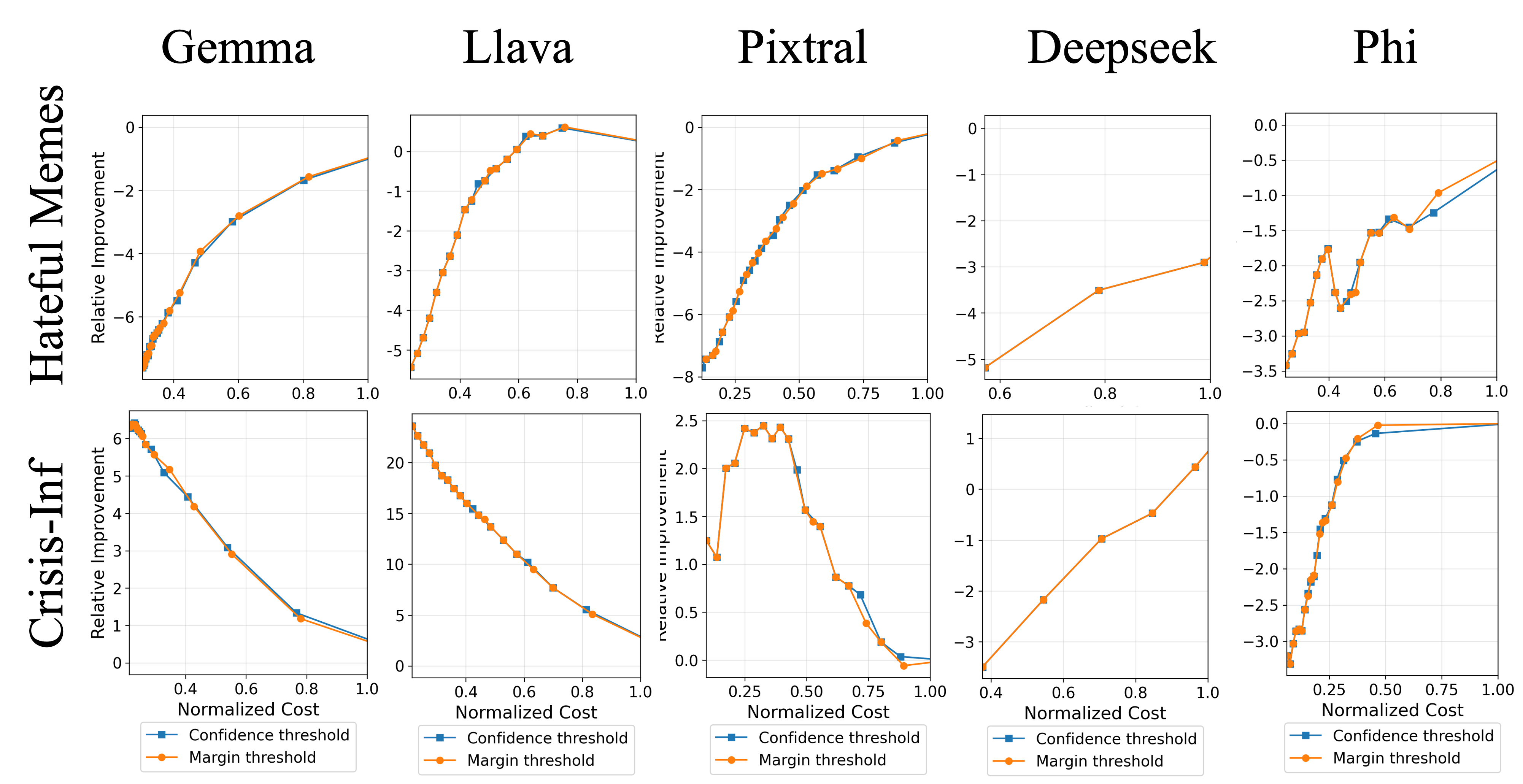}
\vspace{-5pt}
\caption{Relative improvement ($RI$, \%) in balanced accuracy vs.\ cost (normalized) curve by varying the threshold on model confidence to accept an answer for text-only input, for both confidence-based and margin-gap-based thresholding. Results for Hateful Memes and Crisis Informative is shown here, full results are in Fig. \ref{fig:conf_vs_marg} (Appendix~\ref{appndx:perf_with_th}). Cost is normalized w.r.t.\ the cost of text+image input (values below $1$ indicate savings; the x-axis is restricted to $[0,1]$, the region in which thresholding can provide a benefit, since beyond a cost of $1$ using text+image directly is the better choice). Moving left to right along the x-axis corresponds to increasing threshold values. In general, higher thresholds yield better $RI$. Confidence-based and margin-gap-based thresholding show almost identical (overlapping) performance-vs-cost trends throughout, indicating that either can serve as a representative instantiation of our proposed method.}
\label{fig:conf_vs_marg_2row}
\end{figure}

\subsection{Performance Improvement with Thresholding}
\label{sec_thrs_example}

The previous section showed that higher-confidence answers are, in general, more likely to be correct. We now examine the performance gains obtainable at different confidence and margin-gap thresholds. Concretely, given a threshold (e.g., $0.6$), if the text-only answer has a confidence (probability) above the threshold, we accept it as the model's prediction; otherwise, we switch to text+image input and take that answer as the final prediction. This procedure has one notable limitation: there is no way to verify, at decision time, whether the text+image answer is itself correct. We address this with a two-step decision method described in the next section. Relative Improvement ($RI$) achieved across different threshold values, for both confidence-based and margin-gap-based thresholding for Hateful Memes and Crisis Informative datasets are shown in Fig. \ref{fig:conf_vs_marg_2row}, while full results with all datasets are shown in  Fig.~\ref{fig:conf_vs_marg} in Appendix (see caption for the overall trend).

The x-axis of the figure is expressed in terms of cost rather than threshold value directly, since cost is itself an important performance indicator alongside relative improvement (y-axis). Cost is computed as follows: for a given threshold, let $L_N$ denote the number of samples whose text-only confidence falls below the threshold (and therefore require text+image input), and $L$ the total number of samples. The fraction $L_N/L$ is multiplied by the average text+image inference cost $C_B$ for that dataset (Section~\ref{subsec:mode_cost}) and added to the average text-only inference cost $C_T$; the resulting sum is normalized by $C_B$, so that a value below $1$ indicates savings relative to always using both modalities.

Relative improvement ($RI$) is computed with respect to the text+image performance. Let $P_B$ denote the performance of the model with both modalities as input, and $P_C$, $P_M$ the performance achieved with confidence-based and margin-gap-based thresholding, respectively\footnote{We use balanced accuracy as the performance metric throughout, since it better reflects performance across imbalanced classes. See Appendix~\ref{appndx:baselines} for a comparison with raw accuracy.}. $RI$ is then given by $(P_C - P_B)/P_B$ for confidence-based thresholding, and $(P_M - P_B)/P_B$ for margin-gap-based thresholding. Exceptions to the general upward trend include Crisis-Informative with Gemma, Llava, and Pixtral, and N24 News with Llava, where the trend runs in the opposite direction.
We adopt the confidence-based method going forward, as it showed a smoother confidence-vs-accuracy relationship in Fig.~\ref{fig:perf_confidence_bin} (Appendix~\ref{appndx:conf_vs_acc}). Table~\ref{tab:RI_Cost_proposed_opt} summarizes the best achievable $RI$ and corresponding cost for each model-dataset pair (see caption for details).

\begin{table}[t]
\centering
\caption{Best achievable relative improvement ($RI$, \%; {\em larger is better}\iia{, definition in text}) in balanced accuracy and corresponding cost (\%; {\em smaller is cheaper}) for the proposed confidence-based thresholding method with respect to using both modalities (text+image) as input, across 30 model-dataset combinations. For each model, the $RI$ column reports the highest $RI$ attainable \iia{with varying threshold} at a cost no greater than that of text+image (i.e., cost $\leq 100\%$), and the Cost column reports the cost at which that $RI$ is attained; an $RI$ of $0$ indicates no threshold improves on text+image within this budget, in which case cost defaults to $100\%$. Cells with a positive $RI$ are shaded \colorbox{green!15}{light green}; cells with cost below $100\%$ are shaded \colorbox{blue!15}{light blue}, while cells at $100\%$ cost (no savings) are shaded \colorbox{gray!15}{light ash}. 17 of the 30 combinations achieve a positive $RI$, confirming that a properly chosen threshold can simultaneously improve performance and reduce cost; of these, 7 attain their peak $RI$ at an intermediate threshold rather than at either extreme, indicating the best threshold is highly dataset- and model-dependent. Averaged across all 30 combinations, the method achieves a mean $RI$ of $3\%$ at a mean cost reduction of $24.4\%$ relative to text+image. \iia{The thresholds are selected on the evaluation data, so these values are an upper bound; the practical setting is in Table~\ref{tab:RI_Cost_proposed_test}.}}
\label{tab:RI_Cost_proposed_opt}
\footnotesize
\begin{tabular}{lcccccccccc}
\toprule
\multirow{2}{*}{Dataset} & \multicolumn{2}{c}{Gemma 12B} & \multicolumn{2}{c}{Llava 13B} & \multicolumn{2}{c}{Pixtral 12B} & \multicolumn{2}{c}{Deepseek 3B} & \multicolumn{2}{c}{Phi3.5 4B} \\
\cmidrule(lr){2-3} \cmidrule(lr){4-5} \cmidrule(lr){6-7} \cmidrule(lr){8-9} \cmidrule(lr){10-11}
 & $RI$ & Cost & $RI$ & Cost & $RI$ & Cost & $RI$ & Cost & $RI$ & Cost \\
\midrule
Hateful Memes
 & 0                        & \cellcolor{gray!15}100
 & \cellcolor{green!15}0.5  & \cellcolor{blue!15}70
 & 0                        & \cellcolor{gray!15}100
 & 0                        & \cellcolor{gray!15}100
 & 0                        & \cellcolor{gray!15}100 \\
Crisis-Informative
 & \cellcolor{green!15}6    & \cellcolor{blue!15}21
 & \cellcolor{green!15}23   & \cellcolor{blue!15}21
 & \cellcolor{green!15}2.5  & \cellcolor{blue!15}30
 & \cellcolor{green!15}0.8  & \cellcolor{gray!15}100
 & 0                        & \cellcolor{gray!15}100 \\
Crisis-Damage
 & \cellcolor{green!15}4    & \cellcolor{blue!15}30
 & 0                        & \cellcolor{blue!15}70
 & 0                        & \cellcolor{gray!15}100
 & 0                        & \cellcolor{blue!15}30
 & 0                        & \cellcolor{gray!15}100 \\
Crisis-Humanitarian
 & 0                        & \cellcolor{gray!15}100
 & \cellcolor{green!15}2    & \cellcolor{blue!15}65
 & 0                        & \cellcolor{gray!15}100
 & \cellcolor{green!15}12   & \cellcolor{blue!15}73
 & \cellcolor{green!15}12   & \cellcolor{blue!15}80 \\
N24 News
 & \cellcolor{green!15}3    & \cellcolor{blue!15}75
 & \cellcolor{green!15}14   & \cellcolor{blue!15}38
 & \cellcolor{green!15}10   & \cellcolor{blue!15}45
 & 0                        & \cellcolor{gray!15}100
 & \cellcolor{green!15}0.3  & \cellcolor{blue!15}60 \\
Reddit Fake Real
 & \cellcolor{green!15}2    & \cellcolor{blue!15}60
 & 0                        & \cellcolor{gray!15}100
 & 0                        & \cellcolor{gray!15}100
 & 0                        & \cellcolor{gray!15}100
 & 0                        & \cellcolor{gray!15}100 \\
\bottomrule
\end{tabular}
\end{table}

\paragraph{Performance Improvement with 2-Step Thresholding.}
\label{sec_2step}

In our previous discussion with Algorithm~\ref{alg:incremental}, we saw that it always defers to the text+image prediction $y_B$ once the text-only confidence $c_T$ falls below $\tau$, regardless of $c_B$. However, this discards potentially useful information: there is no guarantee that $y_B$ is itself correct, and in principle $y_T$ may remain the better answer even after escalation. We therefore refine the escalation step (lines 4--5 of Algorithm~\ref{alg:incremental}) into a two-step decision, given in Algorithm~\ref{alg:twostep}. The first step is unchanged: if $c_T > \tau$, $y_T$ is accepted immediately. Otherwise, the model is queried on $T \cup I$ to obtain $y_B$ and $c_B$ as before, but instead of returning $y_B$ outright, we first check whether $y_T$ and $y_B$ agree; if so, the shared prediction is returned. If they disagree, the {\em inter-modality confidence gap} threshold $x$ 
arbitrates between them: $y_T$ is retained whenever $c_T$ exceeds $c_B$ by at least $x$, and $y_B$ is used otherwise.
Setting $x = \infty$ recovers Algorithm~\ref{alg:incremental} exactly (i.e., $y_B$ is always accepted on disagreement), so Algorithm~\ref{alg:twostep} is a strict generalization that introduces one additional tunable parameter, $x$.

\begin{wrapfigure}{r}{0.55\textwidth}
\vspace{-25pt}
\begin{minipage}{0.55\textwidth}
\begin{algorithm}[H]
\caption{TwoStepDecision}
\label{alg:twostep}
\footnotesize
\begin{algorithmic}[1]
\Require Model $M$, text input $T$, image input $I$, confidence threshold $\tau$, gap parameter $x$
\Ensure Final predicted label $y$
\State $(y_T, c_T) \gets \textsc{Infer}(M, T)$ \Comment{text-only prediction, confidence}
\If{$c_T > \tau$}
    \State \Return $y_T$ \Comment{accept text-only prediction}
\Else
    \State $(y_B, c_B) \gets \textsc{Infer}(M, T \cup I)$ \Comment{text+image prediction, confidence}
    \If{$y_T = y_B$}
        \State \Return $y_T$ \Comment{both inputs agree}
    \ElsIf{$c_T - c_B \geq x$}
        \State \Return $y_T$ \Comment{text-only more confident by $\geq x$}
    \Else
        \State \Return $y_B$
    \EndIf
\EndIf
\end{algorithmic}
\end{algorithm}
\end{minipage}
\vspace{-15pt}
\end{wrapfigure}
\begin{figure*}
    \centering
    \includegraphics[width=0.85\linewidth]{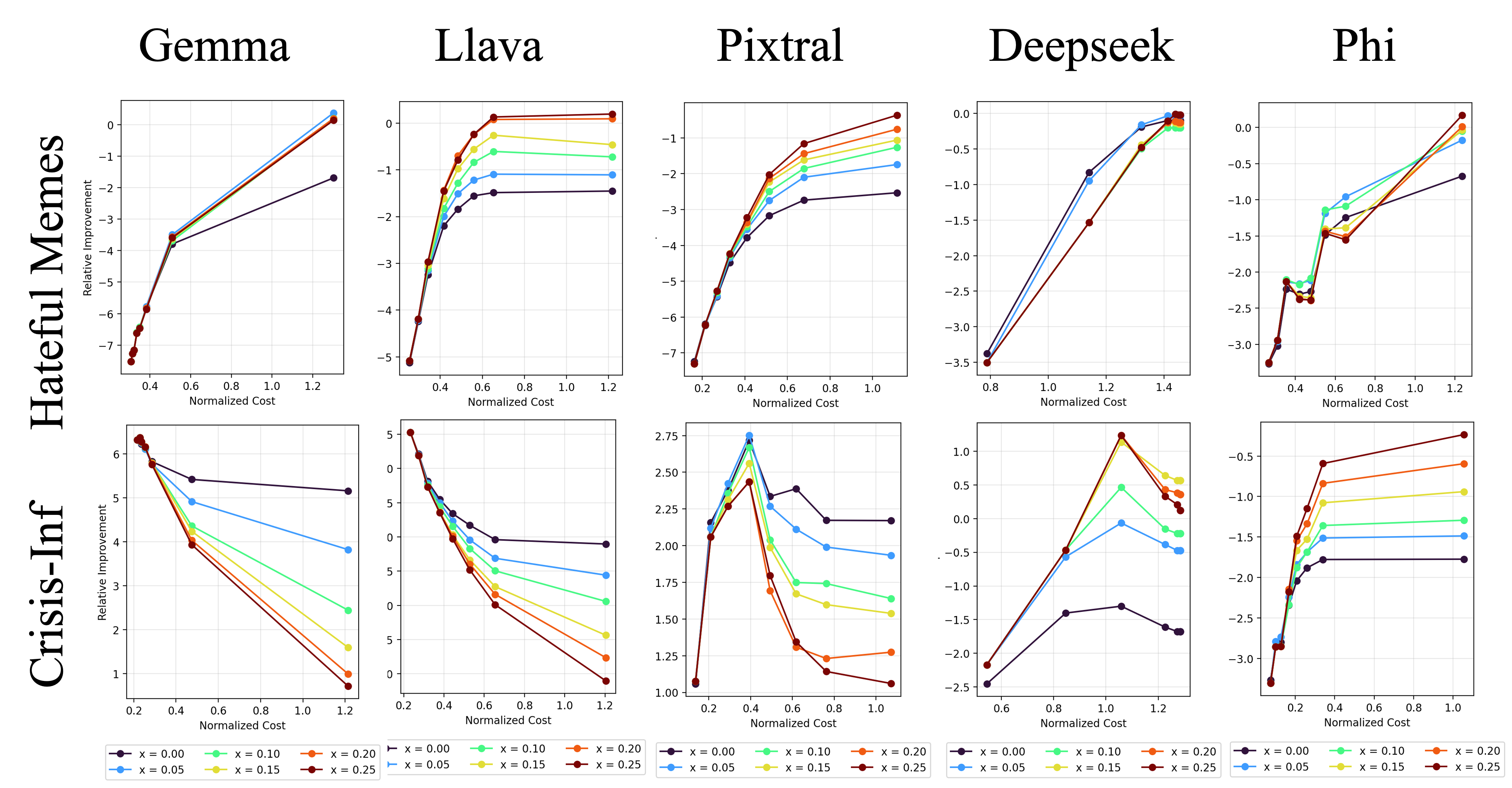}
    \vspace{-2pt}
    \caption{Relative improvement ($RI, \%$) of the proposed two-step decision method (confidence-based thresholding) with respect to using both modalities as input. Results for Hateful Memes and Crisis Informative is shown here, full results are in Fig. \ref{fig:conf_2step} (Appendix~\ref{appndx:perf_with_th}). The decision proceeds in two steps: if the text-only confidence exceeds the threshold, the text-only answer is accepted; otherwise, the model is queried with text+image input. If the two answers agree, that answer is accepted; if they disagree, the final answer is chosen based on the confidence gap between the two, given by $x = $ (confidence with text-only) $-$ (confidence with both modalities). For instance, $x = 0.1$ means the text-only answer is accepted whenever its confidence exceeds that of the text+image answer by at least $0.1$.}
    \label{fig:conf_2step_2row}
\end{figure*}

Fig.~\ref{fig:conf_2step_2row} reports the relative improvement of this two-step method as $x$ is varied for Hateful Memes and Crisis Informative datasets, with the decision rule itself described in the figure's caption. The full results with all datasets are shown in Fig.~\ref{fig:conf_2step} (Appendix~\ref{appndx:perf_with_th}). There is no consistent trend in the value of $x$ that yields the best results across datasets and models; \iia{however, for each dataset and model combination we can add some subtle performance boost by choosing the appropriate value of $x$}. We report the value of $x$ that achieves the highest $RI$ over the cost range $[0,1]$ for each model-dataset pair in Table~\ref{tab:x_value_opt} and Fig.~\ref{fig:x_val_hist} in Appendix~\ref{appndx:perf_with_th} (see captions for details).

\paragraph{Learning the Threshold from Training Data.}

As shown earlier, the best threshold varies across models and datasets, so when training data is available we can learn it directly and check whether the choice transfers to unseen data.\footnote{For datasets that provide a separate held-out test set, we use that set directly for evaluation; otherwise, we split the full dataset into training and testing partitions. Results for the setting without training data, using fixed zero-shot thresholds, are reported in Appendix~\ref{App_Sec:Result_ZS}} For each model-dataset combination, we construct the curve of relative improvement ($RI$, w.r.t.\ text+image input) versus cost as the confidence threshold varies, using the \emph{training} data only. From this curve, we select the threshold with the highest $RI>0$ at a cost below $1$, i.e., cheaper than always using both modalities. If no threshold satisfies both conditions, we default to text+image input. The selected threshold is then applied unchanged to the \emph{test} data. Table~\ref{tab:RI_Cost_proposed_test} summarizes the resulting test-set performance and cost (see caption for details). The corresponding training and test curves are in Fig.~\ref{fig:perf_train_test} (Appendix~\ref{appndx:train}).\footnote{The test curve is not used to obtain our reported results; it is shown only to illustrate how closely the training and test curves agree.} Since text-only input outperforms text+image in several model-dataset pairs, Table~\ref{tab:RI_Cost_proposed_test} also reports the gain over the best fixed modality (\emph{RI to best}). The threshold clearly outperforms it in 7 of the 30 pairs and matches it in 20; in the three pairs marked $^\dagger$, the learned threshold defaults to text-only input.

\begin{table*}[t]
\centering
\caption{Relative improvement ($RI$, \%) in balanced accuracy and corresponding cost (\%) on the \emph{test} split, for confidence-based thresholding with respect to using both modalities as input, where the threshold is learned on the \emph{training} split and transferred directly to test. An $RI$ of 0 indicates no improvement over text+image, in which case cost defaults to 100\%. The $RI$ to both column is relative to text+image input, and the $RI$ to best column gives the gain (\%) over the best fixed modality, i.e., the better of text-only and text+image input for that model-dataset pair (values listed in Table 9, Appendix~\ref{appndx:baselines}); cells marked with $^\dagger$ have a selected cost equal to the text-only cost, so the threshold defaults to text-only input. Cells with a positive $RI$ to both or an $RI$ to best above $0.5$ are shaded \colorbox{green!15}{light green}; cells with a negative $RI$ to both or an $RI$ to best below $-0.5$ are shaded \colorbox{orange!20}{light orange}; cells with cost below 100\% are shaded \colorbox{blue!15}{light blue}, while cells at 100\% cost are shaded \colorbox{gray!15}{light ash}. Of the 30 model-dataset combinations, 14 yield a strictly positive $RI$, 13 leave performance unchanged, and 3 show a small negative $RI$ (largest drop $-2\%$, for Pixtral on Crisis-Humanitarian), reflecting cases where the training-selected threshold did not fully transfer to the test set. Averaged across all 30 combinations, thresholding improves balanced accuracy by 3.0\% while reducing cost to 73.7\% of the full multimodal cost (a 26.3\% average saving). Against the best fixed modality, the average gain is 1.2\% at a lower average cost (73.7\% vs.\ 78.2\%): the threshold clearly outperforms it in 7 combinations, matches it within $\pm0.5$ in 20, and is worse in 3. Also, the average performance improvement and cost reduction are consistent with what we observed in Table~\ref{tab:RI_Cost_proposed_opt}.}
\label{tab:RI_Cost_proposed_test}
\footnotesize
\setlength{\tabcolsep}{2.5pt}
\begin{tabular}{lccccccccccccccc}
\toprule
\multirow{2}{*}{Dataset} & \multicolumn{3}{c}{Gemma 12B} & \multicolumn{3}{c}{Llava 13B} & \multicolumn{3}{c}{Pixtral 12B} & \multicolumn{3}{c}{Deepseek 3B} & \multicolumn{3}{c}{Phi3.5 4B} \\
\cmidrule(lr){2-4} \cmidrule(lr){5-7} \cmidrule(lr){8-10} \cmidrule(lr){11-13} \cmidrule(lr){14-16}
 & \shortstack{$RI$ to\\both} & \shortstack{$RI$ to\\best} & \raisebox{0.6\normalbaselineskip}{Cost} & \shortstack{$RI$ to\\both} & \shortstack{$RI$ to\\best} & \raisebox{0.6\normalbaselineskip}{Cost} & \shortstack{$RI$ to\\both} & \shortstack{$RI$ to\\best} & \raisebox{0.6\normalbaselineskip}{Cost} & \shortstack{$RI$ to\\both} & \shortstack{$RI$ to\\best} & \raisebox{0.6\normalbaselineskip}{Cost} & \shortstack{$RI$ to\\both} & \shortstack{$RI$ to\\best} & \raisebox{0.6\normalbaselineskip}{Cost} \\
\midrule
Hateful Memes
 & 0 & 0.0 & \cellcolor{gray!15}100
 & \cellcolor{green!15}0.2 & 0.2 & \cellcolor{blue!15}75
 & 0 & 0.0 & \cellcolor{gray!15}100
 & 0 & 0.0 & \cellcolor{gray!15}100
 & 0 & 0.0 & \cellcolor{gray!15}100 \\
Crisis-Informative
 & \cellcolor{green!15}6 & -0.3$^\dagger$ & \cellcolor{blue!15}21
 & \cellcolor{green!15}23 & -0.4$^\dagger$ & \cellcolor{blue!15}21
 & \cellcolor{green!15}2.25 & \cellcolor{green!15}1.1 & \cellcolor{blue!15}28
 & \cellcolor{green!15}0.25 & 0.2 & \cellcolor{gray!15}100
 & \cellcolor{orange!20}-0.5 & \cellcolor{orange!20}-0.5 & \cellcolor{blue!15}45 \\
Crisis-Damage
 & \cellcolor{green!15}6 & \cellcolor{green!15}3.5 & \cellcolor{blue!15}40
 & \cellcolor{orange!20}-1 & \cellcolor{orange!20}-1.0 & \cellcolor{blue!15}70
 & 0 & 0.0 & \cellcolor{gray!15}100
 & 0 & 0.0 & \cellcolor{blue!15}30
 & 0 & 0.0 & \cellcolor{gray!15}100 \\
Crisis-Humanitarian
 & 0 & 0.0 & \cellcolor{gray!15}100
 & \cellcolor{green!15}1.5 & \cellcolor{green!15}1.5 & \cellcolor{blue!15}80
 & \cellcolor{orange!20}-2 & \cellcolor{orange!20}-2.0 & \cellcolor{blue!15}70
 & \cellcolor{green!15}13 & \cellcolor{green!15}13.0 & \cellcolor{blue!15}85
 & \cellcolor{green!15}10 & \cellcolor{green!15}8.2 & \cellcolor{blue!15}62 \\
N24 News
 & \cellcolor{green!15}2.75 & 0.2 & \cellcolor{blue!15}75
 & \cellcolor{green!15}15 & 0.3$^\dagger$ & \cellcolor{blue!15}38
 & \cellcolor{green!15}12 & \cellcolor{green!15}10.4 & \cellcolor{blue!15}50
 & 0 & 0.0 & \cellcolor{gray!15}100
 & \cellcolor{green!15}0.25 & 0.2 & \cellcolor{blue!15}60 \\
Reddit Fake Real
 & \cellcolor{green!15}1.75 & \cellcolor{green!15}1.8 & \cellcolor{blue!15}60
 & 0 & 0.0 & \cellcolor{gray!15}100
 & 0 & 0.0 & \cellcolor{gray!15}100
 & 0 & 0.0 & \cellcolor{gray!15}100
 & 0 & 0.0 & \cellcolor{gray!15}100 \\
\bottomrule
\end{tabular}
\end{table*}

\section{Conclusion}
\label{sec:conclusion}

In this work, we explored using the token-level probabilities produced by LMMs to adaptively select modalities, with the goal of reducing multimodal inference cost with minimal performance drop and without the computational overhead of additional training. We started from a simple empirical observation: invoking every available modality is neither necessary nor always beneficial. Across six datasets and five LMMs, text-only input matches or exceeds text+image performance in 9 of the 30 model-dataset pairs, the vision encoder imposes a substantial latency premium whether or not it helps, and the best modality varies across datasets and even across individual samples. We therefore treat modality inclusion as an adaptive, confidence-driven decision: inference starts with text only, and the image is added only when the model's confidence in its text-only answer is low. \iia{To support our hypothesis of using confidence as a cheap decision signal, we showed that higher confidence is generally associated with higher accuracy. We also introduced a two-step variant that arbitrates between the text-only and text+image answers when they disagree.}

\iia{Our evaluation shows that the proposed confidence-driven decision making delivers substantial gains. When training data is available, a threshold learned from the confidence-versus-cost curve on the training split transfers well to test data, improving balanced accuracy by 3.0\% on average while reducing cost by 26.3\% relative to always using both modalities.} Importantly, this requires no retraining of the underlying LMM and no extra computation beyond the confidence scores already produced during ordinary inference, plus a simple performance-cost curve computed on the training data. In short, defaulting to the cheapest modality and escalating only when confidence is low can recover the benefit of full multimodal inference at a fraction of its computational and latency cost.

\subsubsection*{Broader Impact Statement}
This work reduces the cost and latency of multimodal inference by invoking the expensive image modality only when a model’s text-only prediction is not confident enough, which can lower energy use and serving cost and make large multimodal models more accessible on resource-constrained devices. However, our method relies on the heuristic that higher confidence indicates a more likely correct answer. This does not hold uniformly (e.g., on Crisis-Damage and Reddit Fake/Real), and models can be confidently wrong, so the method may skip visual evidence that would have corrected an error. The best threshold is also model- and dataset-dependent and may not transfer to new distributions, and we did not analyze subgroup-level performance on datasets that include sensitive content such as hateful memes and crisis-related posts. Our cost measure is average inference time; samples that are escalated incur both a text-only and a text+image pass, so worst-case latency can exceed that of text+image input. We also evaluate only classification tasks with single-token answers on open models up to 13B parameters; extending the approach to free-form generation, vision-centric tasks, and API-served models is future work. We therefore advise against deploying the method in safety-critical or high-stakes settings (e.g., autonomous driving, medical decision support, content moderation) without domain-specific validation of the confidence signal, threshold, and subgroup behavior, and with appropriate human oversight.



\bibliography{main}

@inproceedings{liu2023llava,
  author    = {Liu, Haotian and Li, Chunyuan and Wu, Qingyang and Lee, Yong Jae},
  title     = {Visual Instruction Tuning},
  booktitle = {Advances in Neural Information Processing Systems},
  pages     = {34892--34916},
  year      = {2023}
}

@article{wu2024qwen2vl,
  author  = {Wang, Peng and Bai, Shuai and Tan, Sinan and Wang, Shijie and Fan, Zhihao and Bai, Jinze and Chen, Keqin and Liu, Xuejing and Wang, Jialin and Ge, Wenbin and Fan, Yang and Dang, Kai and Du, Mengfei and Ren, Xuancheng and Men, Rui and Liu, Dayiheng and Zhou, Chang and Zhou, Jingren and Lin, Junyang},
  title   = {Qwen2-{VL}: Enhancing Vision-Language Model's Perception of the World at Any Resolution},
  journal = {arXiv preprint arXiv:2409.12191},
  year    = {2024}
}

@article{yao2025minicpmv,
  author  = {Yao, Yuan and Yu, Tianyu and Zhang, Ao and Wang, Chongyi and Cui, Junbo and Zhu, Hongji and Cai, Tianchi and Chen, Chi and Li, Haoyu and Zhao, Weilin and He, Zhihui and Chen, Qianyu and Zhou, Ronghua and Zou, Zhensheng and Zhang, Haoye and Hu, Shengding and Zheng, Zhi and Zhou, Jie and Cai, Jie and Han, Xu and Zeng, Guoyang and Li, Dahai and Liu, Zhiyuan and Sun, Maosong},
  title   = {Efficient {GPT-4V} Level Multimodal Large Language Model for Deployment on Edge Devices},
  journal = {Nature Communications},
  volume  = {16},
  pages   = {5509},
  year    = {2025}
}

@article{jin2024efficientmllm,
  author  = {Jin, Yizhang and Li, Jian and Liu, Yexin and Gu, Tianjun and Wu, Kai and Jiang, Zhengkai and He, Muyang and Zhao, Bo and Tan, Xin and Gan, Zhenye and Wang, Yabiao and Wang, Chengjie and Ma, Lizhuang},
  title   = {Efficient Multimodal Large Language Models: A Survey},
  journal = {Visual Intelligence},
  volume  = {3},
  number  = {1},
  pages   = {27},
  year    = {2025}
}

@article{wu2025modalimbalance,
  author  = {Wu, Chen Henry and Kale, Neil and Raghunathan, Aditi},
  title   = {Mitigating Modal Imbalance in Multimodal Reasoning},
  journal = {arXiv preprint arXiv:2510.02608},
  year    = {2025}
}

@article{zhang2024missingmodality,
  author  = {Zhang, Renjie and Wu, Xiang and Zheng, Zhedong},
  title   = {A Comprehensive Survey on Deep Multimodal Learning with Missing Modality},
  journal = {arXiv preprint arXiv:2409.07825},
  year    = {2024}
}

@inproceedings{ma2022robust,
  author    = {Ma, Mengmeng and Ren, Jian and Zhao, Long and Testuggine, Davide and Peng, Xi},
  title     = {Are Multimodal Transformers Robust to Missing Modality?},
  booktitle = {Proceedings of the IEEE/CVF Conference on Computer Vision and Pattern Recognition (CVPR)},
  year      = {2022}
}

@inproceedings{lee2023multimodalprompting,
  author    = {Lee, Yi-Lun and Tsai, Yi-Hsuan and Chiu, Wei-Chen and Lee, Chen-Yu},
  title     = {Multi-modal Prompting with Missing Modalities for Visual Recognition},
  booktitle = {Proceedings of the IEEE/CVF Conference on Computer Vision and Pattern Recognition (CVPR)},
  pages     = {14943--14952},
  year      = {2023}
}

@inproceedings{tang2023multipleexiting,
  author    = {Tang, Shengkun and Wang, Yaqing and Kong, Zhenglun and Zhang, Tianchi and Li, Yao and Ding, Caiwen and Wang, Yanzhi and Liang, Yi and Xu, Dongkuan},
  title     = {You Need Multiple Exiting: Dynamic Early Exiting for Accelerating Unified Vision Language Model},
  booktitle = {Proceedings of the IEEE/CVF Conference on Computer Vision and Pattern Recognition (CVPR)},
  pages     = {10781--10791},
  year      = {2023}
}

@inproceedings{schuster2022calm,
  author    = {Schuster, Tal and Fisch, Adam and Gupta, Jai and Dehghani, Mostafa and Bahri, Dara and Tran, Vinh and Tay, Yi and Metzler, Donald},
  title     = {Confident Adaptive Language Modeling},
  booktitle = {Advances in Neural Information Processing Systems},
  year      = {2022}
}

@inproceedings{chen2024eellm,
  author    = {Chen, Yanxi and Pan, Xuchen and Li, Yaliang and Ding, Bolin and Zhou, Jingren},
  title     = {{EE-LLM}: Large-Scale Training and Inference of Early-Exit Large Language Models with 3{D} Parallelism},
  booktitle = {Proceedings of the 41st International Conference on Machine Learning (ICML)},
  year      = {2024}
}

@article{fedus2022switch,
  author  = {Fedus, William and Zoph, Barret and Shazeer, Noam},
  title   = {Switch Transformers: Scaling to Trillion Parameter Models with Simple and Efficient Sparsity},
  journal = {Journal of Machine Learning Research},
  volume  = {23},
  number  = {120},
  pages   = {1--39},
  year    = {2022}
}

@inproceedings{elhoushi2024layerskip,
  author    = {Elhoushi, Mostafa and Shrivastava, Akshat and Liskovich, Diana and Hosmer, Basil and Wasti, Bram and Lai, Liangzhen and Mahmoud, Anas and Acun, Bilge and Agarwal, Saurabh and Roman, Ahmed and Aly, Ahmed and Chen, Beidi and Wu, Carole-Jean},
  title     = {LayerSkip: Enabling Early Exit Inference and Self-Speculative Decoding},
  booktitle = {Proceedings of the 62nd Annual Meeting of the Association for Computational Linguistics (ACL)},
  year      = {2024}
}

@article{chen2023frugalgpt,
  author  = {Chen, Lingjiao and Zaharia, Matei and Zou, James},
  title   = {{FrugalGPT}: How to Use Large Language Models While Reducing Cost and Improving Performance},
  journal = {arXiv preprint arXiv:2305.05176},
  year    = {2023}
}

@inproceedings{ong2025routellm,
  author    = {Ong, Isaac and Almahairi, Amjad and Wu, Vincent and Chiang, Wei-Lin and Wu, Tianhao and Gonzalez, Joseph E. and Kadous, M. Waleed and Stoica, Ion},
  title     = {{RouteLLM}: Learning to Route {LLM}s from Preference Data},
  booktitle = {Proceedings of the International Conference on Learning Representations (ICLR)},
  year      = {2025}
}

@inproceedings{ding2024hybridllm,
  author    = {Ding, Dujian and Mallick, Ankur and Wang, Chi and Sim, Robert and Mukherjee, Subhabrata and Ruhle, Victor and Lakshmanan, Laks V. S. and Awadallah, Ahmed Hassan},
  title     = {Hybrid {LLM}: Cost-Efficient and Quality-Aware Query Routing},
  booktitle = {Proceedings of the International Conference on Learning Representations (ICLR)},
  year      = {2024}
}

@article{yao2024calmmdrive,
  author  = {Yao, Ruoyu and Wang, Yubin and Liu, Haichao and Yang, Rui and Peng, Zengqi and Zhu, Lei and Ma, Jun},
  title   = {{CALMM-Drive}: Confidence-Aware Autonomous Driving with Large Multimodal Model},
  journal = {arXiv preprint arXiv:2412.04209},
  year    = {2024}
}

@article{tian2024drivevlm,
  author  = {Tian, Xiaoyu and Gu, Junru and Li, Bailin and Liu, Yicheng and Wang, Yang and Zhao, Zhiyong and Zhan, Kun and Jia, Peng and Lang, Xianpeng and Zhao, Hang},
  title   = {{DriveVLM}: The Convergence of Autonomous Driving and Large Vision-Language Models},
  journal = {arXiv preprint arXiv:2402.12289},
  year    = {2024}
}

@inproceedings{cui2024survey,
  author    = {Cui, Can and Ma, Yunsheng and Cao, Xu and Ye, Wenqian and Zhou, Yang and Liang, Kaizhao and Chen, Jintai and Lu, Juanwu and Yang, Zichong and Liao, Kuei-Da and Wang, Ziran},
  title     = {A Survey on Multimodal Large Language Models for Autonomous Driving},
  booktitle = {Proceedings of the IEEE/CVF Winter Conference on Applications of Computer Vision Workshops (WACVW)},
  pages     = {958--979},
  year      = {2024}
}

@article{zheng2025edgellm,
  author  = {Zheng, Yue and Chen, Yuhao and Qian, Bin and Shi, Xiufang and Shu, Yuanchao and Chen, Jiming},
  title   = {A Review on Edge Large Language Models: Design, Execution, and Applications},
  journal = {ACM Computing Surveys},
  volume  = {57},
  number  = {8},
  pages   = {1--35},
  year    = {2025}
}

@article{kiela2020hateful,
  title={The hateful memes challenge: Detecting hate speech in multimodal memes},
  author={Kiela, Douwe and Firooz, Hamed and Mohan, Aravind and Goswami, Vedanuj and Singh, Amanpreet and Ringshia, Pratik and Testuggine, Davide},
  journal={Advances in neural information processing systems},
  volume={33},
  pages={2611--2624},
  year={2020}
}

@online{crisis_data,
	year          = "2024",
	title         = "CrisisMMD Data",
	author  = "QCRI",
	url     = "https://huggingface.co/datasets/QCRI/CrisisMMD/viewer/damage",
	lastaccessed  = "Nov 18, 2026",
    organization = "Qatar Computing Research Institute"
}

@inproceedings{nakamura2020fakeddit,
  title={Fakeddit: A new multimodal benchmark dataset for fine-grained fake news detection},
  author={Nakamura, Kai and Levy, Sharon and Wang, William Yang},
  booktitle={Proceedings of the twelfth language resources and evaluation conference},
  pages={6149--6157},
  year={2020}
}

@inproceedings{wang2022n24news,
  title={N24news: A new dataset for multimodal news classification},
  author={Wang, Zhen and Shan, Xu and Zhang, Xiangxie and Yang, Jie},
  booktitle={Proceedings of the thirteenth language resources and evaluation conference},
  pages={6768--6775},
  year={2022}
}
\bibliographystyle{tmlr}

\appendix
\section{Appendix}

\subsection{Experimental Setup}
\label{appndx:setup}

\paragraph{Models.} We evaluate five open vision-language models spanning different families and sizes: Gemma-3-12b-it (Gemma 12B), Llava-1.5-13b-hf (Llava 13B), Pixtral 12B, Deepseek-VL2-tiny (Deepseek 3B), and Phi-3.5-vision-instruct (Phi3.5 4B).

\begin{wraptable}{r}{0.6\linewidth}
\vspace{-15pt}
\centering
\captionsetup{font=small}
\caption{Number of classes and random-guess baseline of each dataset.}
\label{tab:dataset_info}
{\footnotesize
\begin{tabular}{lcc}
\toprule
Dataset & \# Classes ($N$) & Random Guess (\%) \\
\midrule
Hateful Memes        & 2  & 50.00 \\
Crisis-Informative   & 2  & 50.00 \\
Crisis-Damage        & 3  & 33.33 \\
Crisis-Humanitarian  & 8  & 12.50 \\
N24 News             & 24 & 4.16  \\
Reddit Fake/Real     & 2  & 50.00 \\
\bottomrule
\end{tabular}}
\vspace{-15pt}
\end{wraptable}
\paragraph{Datasets.} We use six classification datasets: Hateful Memes, Crisis-Informative, Crisis-Damage, Crisis-Humanitarian, N24 News, and Reddit Fake/Real. Table~\ref{tab:dataset_info} lists the number of classes of each dataset, which also determines the random-guess baseline ($1/N$) used for balanced accuracy. 

\paragraph{Metrics and cost.} Performance is reported as balanced accuracy unless stated otherwise (see Section~\ref{appndx:baselines} for why). Relative improvement ($RI$) is computed with respect to the text+image performance. Cost is the average inference time (end to end, from input to final output), normalized by the average inference time of text+image input, so that a value below $1$ indicates savings over always using both modalities. We used A800 GPUs to run the inferences, and one task was always assigned to one GPU with batch size = 1 to mimic the actual user query.

\subsection{Prompt Details}
\label{appndx:prompts}

As discussed in Section~\ref{subsec:prompting}, we use the same prompt template for every dataset and model, and each prompt asks the model to answer with a single pre-specified token that represents the class label, so that the confidence of the prediction is read from the next-token probability distribution at a single decoding step. Some models use a slightly different chat format, which required minor changes to how the prompt is wrapped, but the underlying query is unchanged.

The following is a sample prompt. The prompt changes with the task type and the number of classes, while the template is kept fixed. We ensure that each class letter maps to a single token in every model's vocabulary, so the next-token probability directly reflects the model's confidence in a class.
\begin{tcolorbox}[
  colback=gray!10, colframe=gray!80, boxrule=0.5pt,
  left=4pt, right=4pt, top=3pt, bottom=3pt,
  fontupper=\footnotesize\ttfamily,
  title={\footnotesize\textbf{Prompt template (Crisis-Humanitarian)}}
]
\textbf{System:} You are a text classification assistant that analyzes input
to find who/what was affected by natural disaster. Analyze the input and
classify the effect of damage in only one of the following classes:
a) Affected individuals, b) Infrastructure and utility damage,
c) Injured or dead people, d) Missing or found people,
e) Not humanitarian, f) Other relevant information,
g) Rescue, volunteering, or donation effort, h) Vehicle damage.
Only return the corresponding letter of the class: `a', `b', `c', `d',
`e', `f', `g', or `h'.

\textbf{User:} \{input\_text\} \; [\{image\} \emph{(added only in the text+image setting)}]
\end{tcolorbox}

\subsection{Baselines: Text-only and Text+Image Performance}
\label{appndx:baselines}

This subsection reports the two baselines against which all thresholding strategies are compared: text-only input and text+image (both-modality) input. Table~\ref{tab:perf_comparison_b_acc} reports balanced accuracy and Table~\ref{tab:perf_comparison_acc} reports raw accuracy for Gemma 12B and Pixtral 12B on all six datasets. ``Rel. Impr.'' is the relative change from text-only to text+image, $(P_{\text{both}} - P_{\text{text}})/P_{\text{text}} \times 100$. Also, Table~\ref{tab:app_best_fixed} reports balanced accuracy for all five models (on all datasets), together with the best fixed modality.

We use balanced accuracy throughout the paper because raw accuracy can be misleading on imbalanced datasets. The clearest case is Crisis-Damage: raw accuracy suggests that adding the image improves performance by $42.32\%$ (Gemma) and $89.91\%$ (Pixtral), whereas balanced accuracy shows $-2.40\%$ and $+8.95\%$, with all values close to the random-guess baseline of $33.33\%$. The two metrics can even disagree on the sign of the change: for Pixtral on Crisis-Informative, raw accuracy improves by $3.25\%$ while balanced accuracy drops by $1.11\%$, and for Gemma on Crisis-Humanitarian, raw accuracy drops by $6.67\%$ while balanced accuracy improves by $21.64\%$.

\begin{table}[htbp]
\centering
\caption{Balanced accuracy of Gemma and Pixtral model across datasets. ``Rel. Impr.'' is the relative improvement (\%) from text-only to text+image. The cells highlighted in orange (Crisis-Damage) are cases where both inputs perform close to the random-guess baseline.}
\label{tab:perf_comparison_b_acc}
\footnotesize
\begin{tabular}{lccccccc}
\toprule
\multirow{2}{*}{Dataset} & \multirow{2}{*}{\shortstack{Random\\Guess}} & \multicolumn{2}{c}{Gemma 12B} & \multirow{2}{*}{\shortstack{Rel. Impr.\\(text to both)}} & \multicolumn{2}{c}{Pixtral 12B} & \multirow{2}{*}{\shortstack{Rel. Impr.\\(text to both)}}\\
\cmidrule(lr){3-4} \cmidrule(lr){6-7}
 & & Text & Text + Image & & Text & Text + Image & \\
\midrule
Hateful Memes        & 50.00 & 69.08 & 74.76 & 8.22  & 67.15 & 72.90 & 8.56  \\
Crisis-Informative   & 50.00 & 68.13 & 64.11 & -5.90 & 58.66 & 58.01 & -1.11 \\
Crisis-Damage        & 33.33 & 36.23 & 35.36 & \cellcolor{orange!60}-2.40 & 35.07 & 38.21 & \cellcolor{orange!60} 8.95  \\
Crisis-Humanitarian  & 12.50 & 45.47 & 55.31 & 21.64 & 36.15 & 45.89 & 26.94 \\
N24 News             & 4.16  & 59.51 & 58.04 & -2.47 & 50.62 & 49.90 & -1.42 \\
Reddit Fake/Real     & 50.00 & 58.52 & 58.72 & 0.34  & 56.70 & 57.77 & 1.89  \\
\bottomrule
\end{tabular}
\end{table}

\begin{table}[htbp]
\centering
\caption{Accuracy of Gemma and Pixtral model across datasets. ``Rel. Impr.'' is the relative improvement (\%) from text-only to text+image. Orange cells (Crisis-Damage) show large improvements in raw accuracy that are not reflected in balanced accuracy (Table~\ref{tab:perf_comparison_b_acc}); yellow cells mark cases where raw accuracy and balanced accuracy disagree on the sign of the change.}
\label{tab:perf_comparison_acc}
\footnotesize
\begin{tabular}{lcccccc}
\toprule
\multirow{2}{*}{Dataset} & \multicolumn{2}{c}{Gemma 12B} & \multirow{2}{*}{\shortstack{Rel. Impr.\\(text to both)}} & \multicolumn{2}{c}{Pixtral 12B} & \multirow{2}{*}{\shortstack{Rel. Impr.\\(text to both)}} \\
\cmidrule(lr){2-3} \cmidrule(lr){5-6}
 & Text & Text + Image & & Text & Text + Image & \\
\midrule
Hateful Memes        & 67.14 & 71.41 & 6.36  & 64.66 & 70.53 & 9.08  \\
Crisis-Informative   & 73.25 & 71.80 & -1.98 & 63.37 & 65.43 & \cellcolor{yellow!60}3.25  \\
Crisis-Damage        & 44.61 & 63.49 & \cellcolor{orange!60}42.32 & 33.70 & 64.00 & \cellcolor{orange!60}89.91 \\
Crisis-Humanitarian  & 43.95 & 41.02 & \cellcolor{yellow!60}-6.67 & 45.59 & 46.83 & 2.72  \\
N24 News             & 62.86 & 62.26 & -0.95 & 53.36 & 49.43 & -7.37 \\
Reddit Fake/Real     & 58.52 & 58.72 & 0.34  & 56.71 & 57.78 & 1.89  \\
\bottomrule
\end{tabular}
\end{table}

\begin{table}[t]
\centering
\caption{Balanced accuracy (\%) of text-only input, text+image input, and the best fixed modality (the higher of the two) for all 30 model-dataset pairs. The best fixed modality is the reference used for the \emph{RI to best} column of Table~\ref{tab:RI_Cost_proposed_test}.}
\label{tab:app_best_fixed}
\footnotesize
\begin{tabular}{llccc}
\toprule
Dataset & Model & Text & Text+Image & Best fixed \\
\midrule
Hateful Memes & Gemma 12B & 69.08 & 74.76 & 74.76 \\
 & Llava 13B & 60.86 & 64.40 & 64.40 \\
 & Pixtral 12B & 67.15 & 72.90 & 72.90 \\
 & Phi3.5 4B & 65.85 & 68.33 & 68.33 \\
 & Deepseek 3B & 52.69 & 55.95 & 55.95 \\
\midrule
Crisis-Informative & Gemma 12B & 68.13 & 64.11 & 68.13 \\
 & Llava 13B & 65.02 & 52.63 & 65.02 \\
 & Pixtral 12B & 58.66 & 58.01 & 58.66 \\
 & Phi3.5 4B & 57.58 & 59.83 & 59.83 \\
 & Deepseek 3B & 55.73 & 58.14 & 58.14 \\
\midrule
Crisis-Damage & Gemma 12B & 36.23 & 35.36 & 36.23 \\
 & Llava 13B & 33.81 & 34.48 & 34.48 \\
 & Pixtral 12B & 35.07 & 37.29 & 37.29 \\
 & Phi3.5 4B & 34.01 & 34.71 & 34.71 \\
 & Deepseek 3B & 33.30 & 33.30 & 33.30 \\
\midrule
Crisis-Humanitarian & Gemma 12B & 45.47 & 55.31 & 55.31 \\
 & Llava 13B & 43.09 & 44.57 & 44.57 \\
 & Pixtral 12B & 36.15 & 45.89 & 45.89 \\
 & Phi3.5 4B & 41.38 & 42.62 & 42.62 \\
 & Deepseek 3B & 22.80 & 22.42 & 22.80 \\
\midrule
N24 News & Gemma 12B & 59.51 & 58.04 & 59.51 \\
 & Llava 13B & 68.17 & 59.46 & 68.17 \\
 & Pixtral 12B & 50.62 & 49.90 & 50.62 \\
 & Phi3.5 4B & 63.54 & 64.82 & 64.82 \\
 & Deepseek 3B & 28.28 & 31.26 & 31.26 \\
\midrule
Reddit Fake Real & Gemma 12B & 58.52 & 58.72 & 58.72 \\
 & Llava 13B & 52.32 & 57.13 & 57.13 \\
 & Pixtral 12B & 56.70 & 57.76 & 57.76 \\
 & Phi3.5 4B & 53.89 & 60.47 & 60.47 \\
 & Deepseek 3B & 52.61 & 58.50 & 58.50 \\
\bottomrule
\end{tabular}
\end{table}

\subsection{Probability Distribution of Output Tokens}
\label{sec_prob_dist}

\begin{sidewaysfigure}
    \centering
    \includegraphics[width=\textheight]{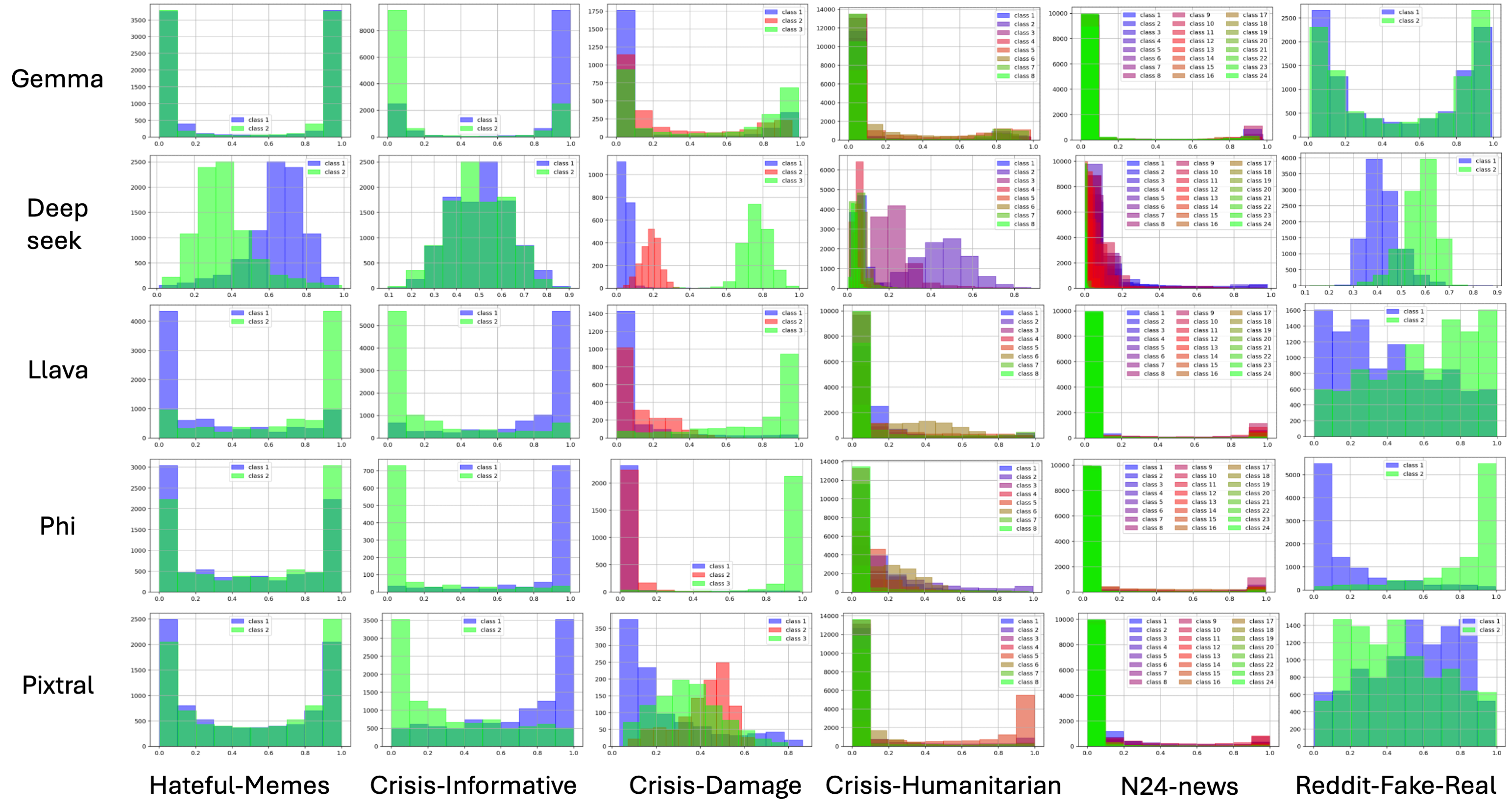}
    \caption{Distribution of the output token probability (model confidence) for different datasets and models (input type: text only). The figure shows the prediction-level confidence distribution only; it is not tied to correctness, and simply shows that different models and datasets have different confidence profiles.}
    \label{fig:prob_dist_token}
\end{sidewaysfigure}

Our framework relies on the next-token probability distribution at the decoding step where the answer is produced. Fig.~\ref{fig:prob_dist_token} shows the distribution of the maximum token probability (the model's confidence in its answer) across all samples, for each dataset and model with text-only input.

Analogous distributions can be obtained for any other modality or combination of modalities. The per-class token distributions vary considerably across both models and datasets: Gemma, for instance, is highly confident on Hateful Memes and Crisis-Informative, while Deepseek is almost clueless on the very same two datasets. This immediately suggests that a single, fixed confidence threshold is unlikely to work well across models and datasets, and in most cases will need to be tuned at the sample level.
Overall, these distributions carry three pieces of information: (i) token-level (class-wise) probabilities differ from one class to another, (ii) how sharply the model distinguishes the correct class reflects its confidence, and (iii) how well-suited the model is for the current task under the current prompt\footnote{Model performance may vary considerably with a different prompt.}. 

\subsection{Confidence vs Accuracy}
\label{appndx:conf_vs_acc}

\begin{figure*}
\centering
\includegraphics[width=0.85\linewidth]{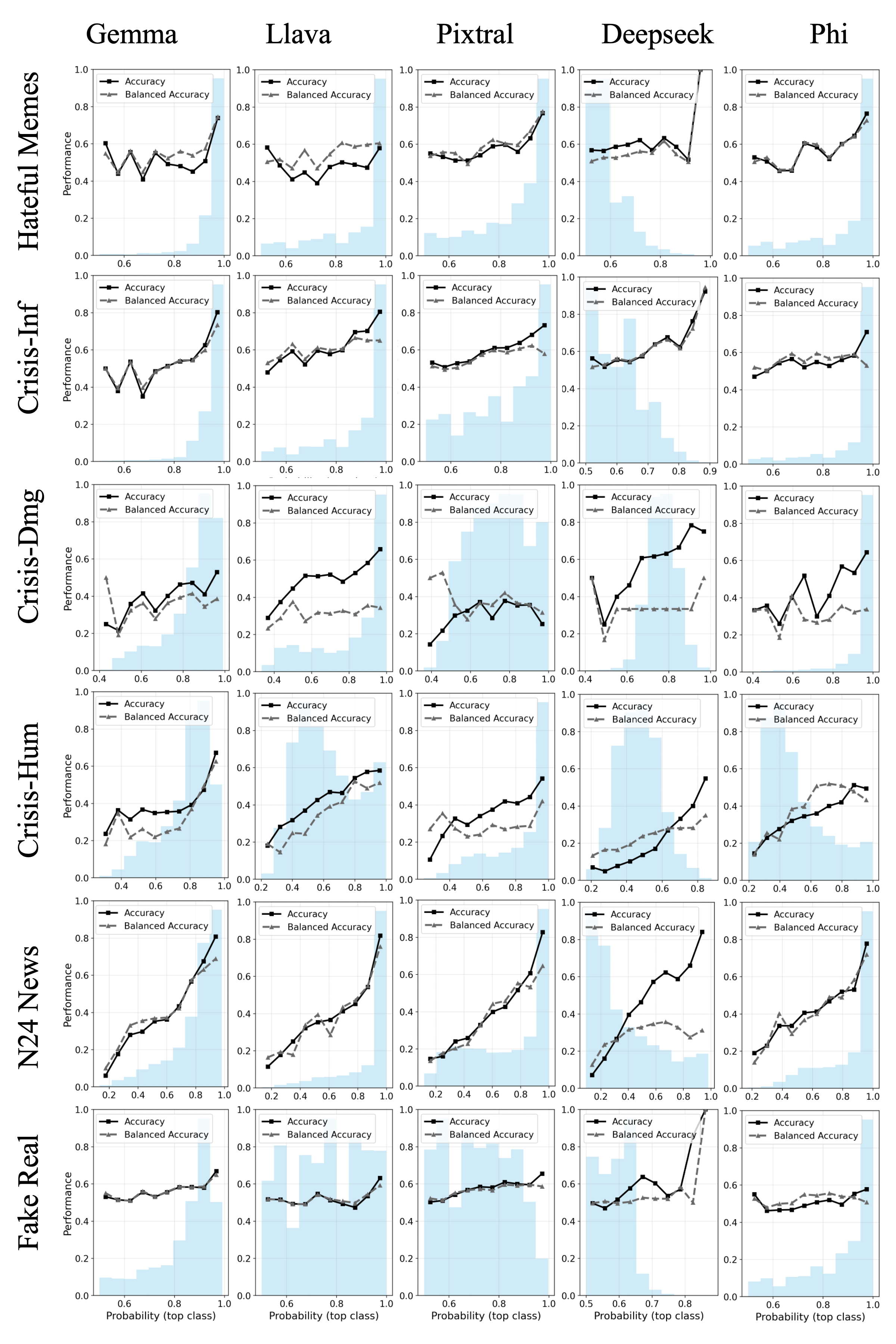}
\vspace{-15pt}
\caption{Accuracy and balanced accuracy as a function of model confidence, for text-only input, across 30 model-dataset combinations (six datasets, five VLMs). The x-axis bins predictions into equal-sized probability (confidence) ranges; for each bin, we report the accuracy and balanced accuracy of predictions falling within that bin. An upward trend indicates that higher-confidence predictions are more likely to be correct.}
\label{fig:perf_confidence_bin}
\end{figure*}

\begin{figure*}
    \centering
    \includegraphics[width=0.85\linewidth]{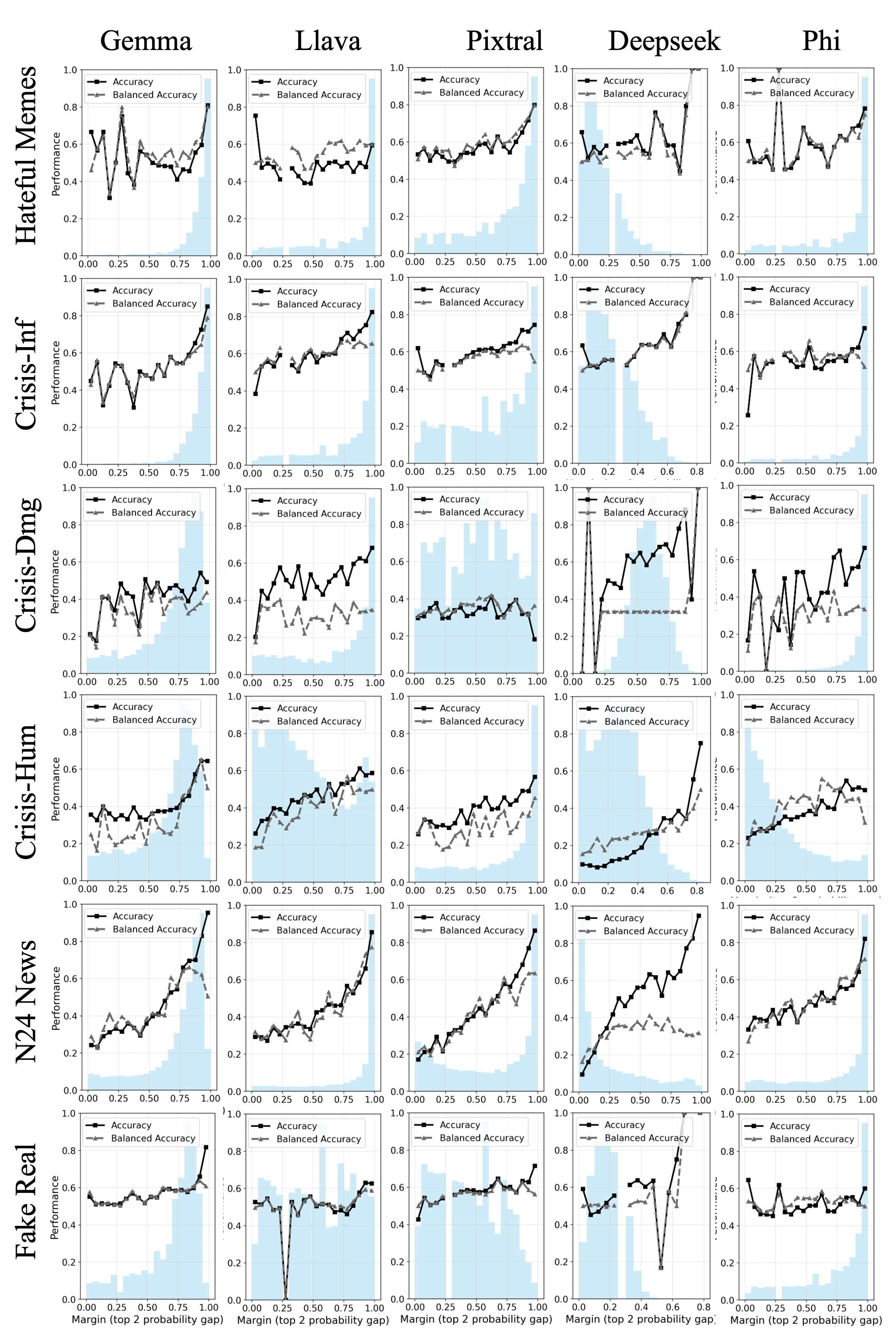}
    \vspace{-15pt}
    \caption{Accuracy and balanced accuracy as a function of margin gap, for text-only input. The x-axis bins predictions into equal-sized margin ranges; for each bin, we report the accuracy and balanced accuracy of predictions falling within that bin. An upward trend indicates that predictions with higher-margin gaps are more likely to be correct.}
    \label{fig:perf_margin_bin}
\end{figure*}

Fig. \ref{fig:perf_confidence_bin} shows the confidence (bin) vs accuracy (raw and balanced) for all 30 model-dataset combination. As described in the main body of the paper: accuracy shows an upward trend in 29 of the 30 cases, and balanced accuracy in 22 of the
30. Moreover, Fig. \ref{fig:perf_margin_bin} shows the margin gap (bin) vs accuracy (raw and balanced) for all 30 model-dataset combination. For this case we see an upward trend in 26 of the 30 cases for raw accuracy, and in 20 of the 30 for balanced accuracy. The margin gap results follow a broadly similar trend to the confidence results, but are somewhat noisier. We attribute this mainly to the samples being distributed less uniformly across the margin-gap bins than across the confidence bins, so that some bins contain few samples.

\subsection{Performance Improvement with Thresholding}
\label{appndx:perf_with_th}

\begin{figure*}
\centering
\vspace{-20pt}
\includegraphics[width=0.85\linewidth]{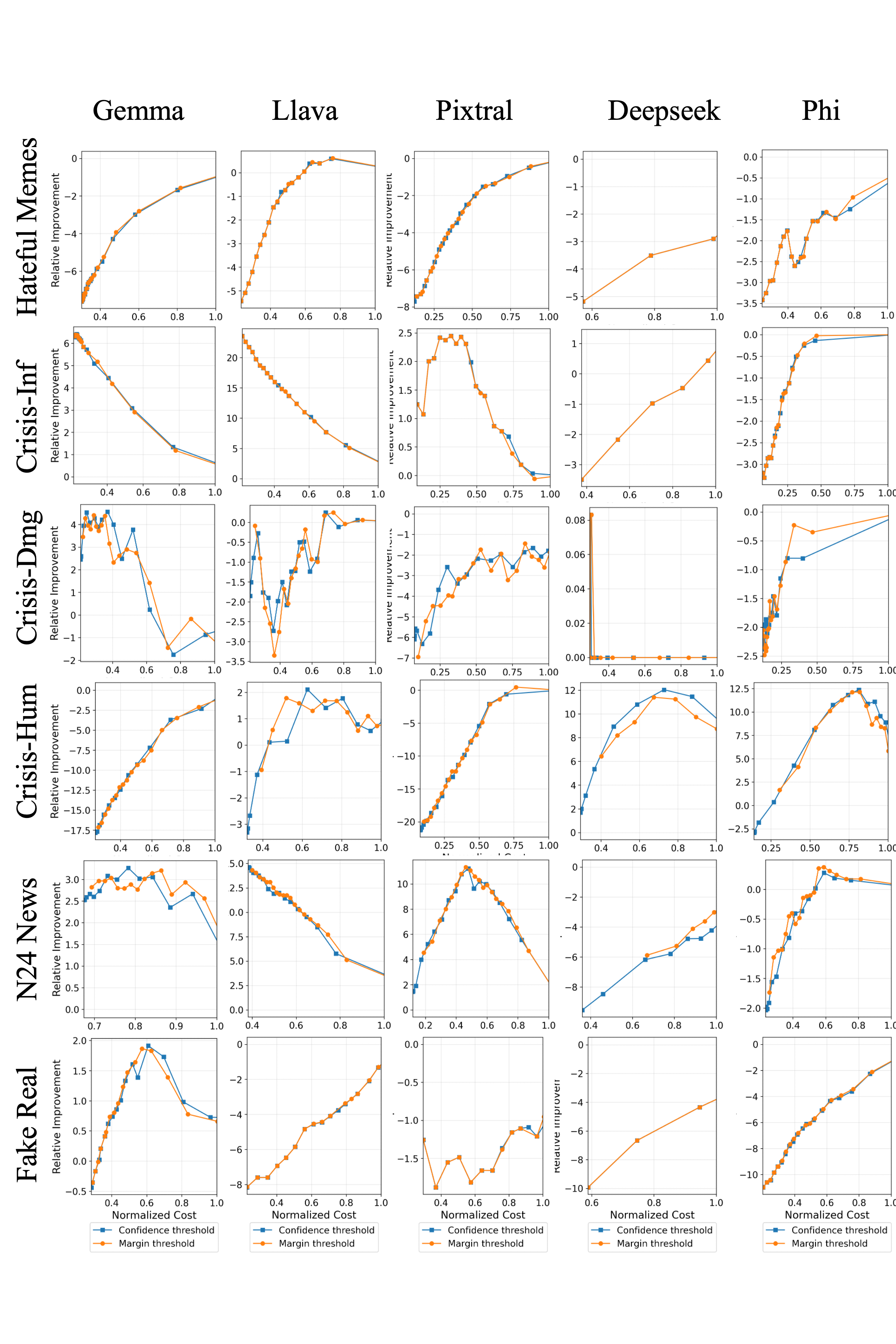}
\vspace{-35pt}
\caption{Relative improvement ($RI$, \%) in balanced accuracy vs.\ cost (normalized) curve by varying the threshold on model confidence to accept an answer for text-only input, for both confidence-based and margin-gap-based thresholding. Cost is normalized w.r.t.\ the cost of text+image input (values below $1$ indicate savings; the x-axis is restricted to $[0,1]$, the region in which thresholding can provide a benefit, since beyond a cost of $1$ using text+image directly is the better choice). Moving left to right along the x-axis corresponds to increasing threshold values. In general, higher thresholds yield better $RI$. Confidence-based and margin-gap-based thresholding show almost identical (overlapping) performance-vs-cost trends throughout, indicating that either can serve as a representative instantiation of our proposed method.}
\label{fig:conf_vs_marg}
\end{figure*}

\begin{figure*}
    \centering
    \includegraphics[width=0.85\linewidth]{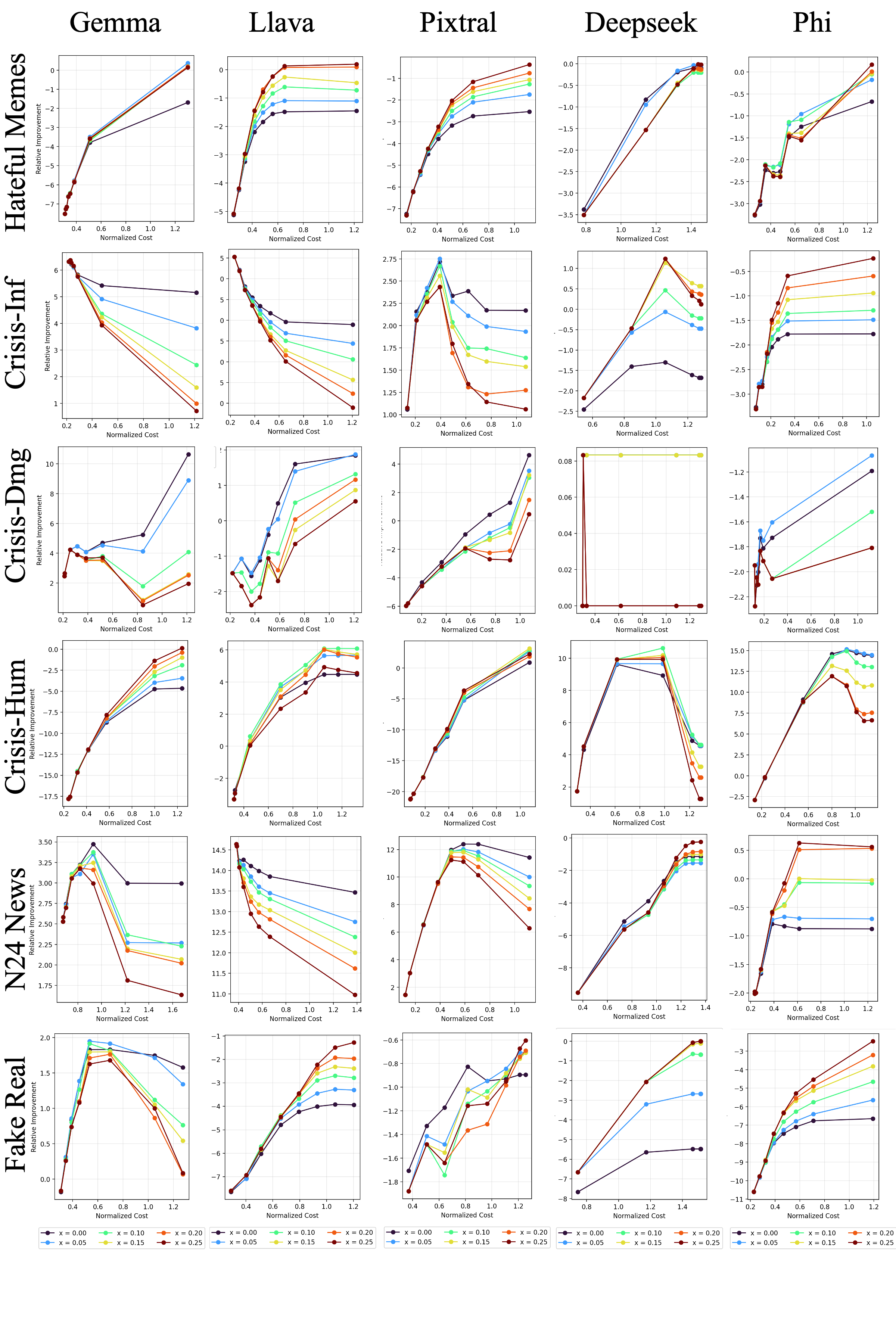}
    \vspace{-40pt}
    \caption{Relative improvement of the proposed two-step decision method (confidence-based thresholding) with respect to using both modalities as input. The decision proceeds in two steps: if the text-only confidence exceeds the threshold, the text-only answer is accepted; otherwise, the model is queried with text+image input. If the two answers agree, that answer is accepted; if they disagree, the final answer is chosen based on the confidence gap between the two, given by $x = $ (confidence with text-only) $-$ (confidence with both modalities). For instance, $x = 0.1$ means the text-only answer is accepted whenever its confidence exceeds that of the text+image answer by at least $0.1$.}
    \label{fig:conf_2step}
\end{figure*}

Fig.~\ref{fig:conf_vs_marg} shows the relative improvement ($RI$) in balanced accuracy against normalized cost for all 30 model-dataset combinations, for both confidence-based and margin-gap-based thresholding. Each point on a curve corresponds to one threshold value, and a point with positive $RI$ and cost below $1$ means that the threshold both improves performance over text+image and saves cost. The two variants overlap almost entirely, which is why we use confidence-based thresholding as the representative instantiation in the main paper. The best achievable $RI$ and the corresponding cost for each model-dataset pair are summarized in the main paper (Table~\ref{tab:RI_Cost_proposed_opt}). \textbf{Performance with 2-Step Thresholding} is shown in Fig.~\ref{fig:conf_2step} with relative improvement using the two-step decision method (Algorithm~\ref{alg:twostep}) as the gap parameter $x$ is varied. Table~\ref{tab:x_value_opt} and Fig.~\ref{fig:x_val_hist} summarize the value of $x$ that attains the highest $RI$ for each model-dataset pair.

\begin{table}[t]
\centering
\begin{minipage}{0.55\textwidth}
\centering
\footnotesize
\caption{Optimum value of $x$ (i.e., the value attaining the highest $RI$ over the cost range $[0,1]$ in Fig.~\ref{fig:conf_2step}) for each model-dataset pair. The optimal $x$ is both dataset- and model-dependent, with no consistent value performing best across the board.}
\begin{tabular}{lccccc}
\toprule
\hspace{25pt} \textbackslash Model & Gemma  & Llava & Pixtral  & Phi3.5  & Deepseek  \\
Dataset \textbackslash & 12B &  13B & 12B &  4B &  3B \\
\midrule
Hateful Memes         & 0.05 &	0.25	& 0.25 & 0	& 0.1 \\
Crisis-Inf...    & 0 & 0 & 0.05 & 0.25 & 0.25 \\
Crisis-Damage         & 0	& 0	& 0  & 0.15 & 0.05 \\
Crisis-Hum...   & 0.25 &	0.1	& 0.15	& 0.1 & 0 \\
N24 News              & 0 &	0 & 0	& 0 & 0.25\\
Fake-Real      & 0.05 & 0.25 & 0.05	& 0.25 & 0.25 \\
\bottomrule
\end{tabular}
\label{tab:x_value_opt}
\end{minipage}%
\hfill
\begin{minipage}{0.43\textwidth}
\centering
\includegraphics[width=0.9\linewidth]{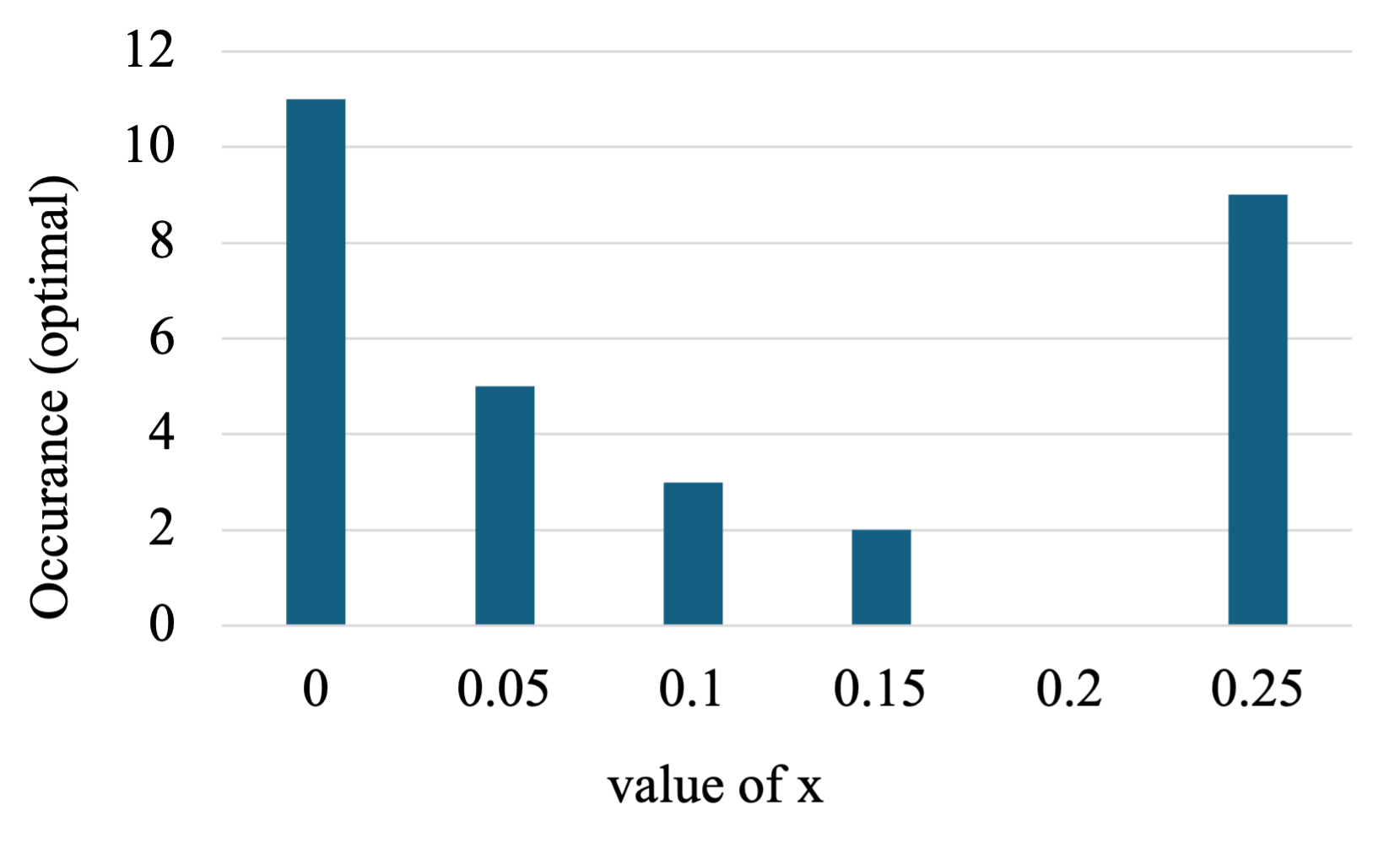}
\vspace{-10pt}
\captionof{figure}{Distribution of the optimum $x$ values from Table~\ref{tab:x_value_opt}, across all 30 model-dataset pairs. The distribution is bimodal, peaking at the two extremes ($x=0$ and $x=0.25$): $x=0$ performs best when text is more informative, while larger values of ($x=0.25$ or larger) performs best when the image contributes additional discriminative information.}
\label{fig:x_val_hist}
\end{minipage}
\end{table}

\subsection{Practical Utility: Training Data Available}
\label{appndx:train}

\begin{figure*}
    \centering
    \includegraphics[width=0.85\linewidth]{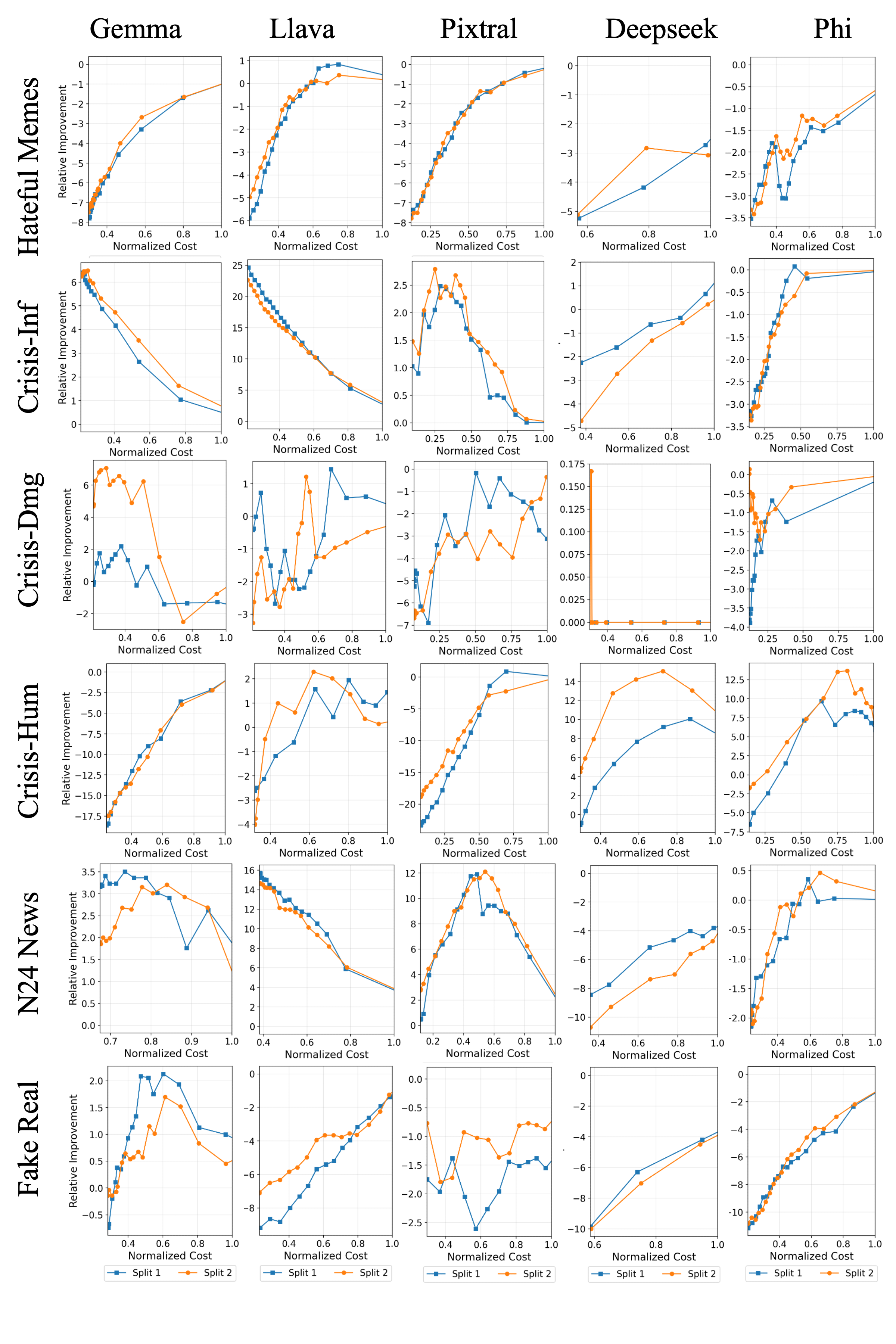}
    \vspace{-15pt}
    \caption{Relative improvement (\%) in balanced accuracy vs cost (normalized) curve by varying the threshold on model confidence to accept an answer for text only input. The threshold is learnt from training data (the blue curve) and is applied on the testing data (the orange curve)}
    \label{fig:perf_train_test}
\end{figure*}

When training data is available, we learn the threshold from the training split and apply it unchanged to the test split. For each model-dataset pair, we first construct the curve of relative improvement ($RI$, w.r.t.\ text+image) versus cost on the \emph{training} data. We then select the threshold with the highest positive $RI$ at a cost below that of always using both modalities; if no such threshold exists, we default to text+image input. Fig.~\ref{fig:perf_train_test} shows the training and testing curves together. The test curve is not used to select the threshold; it is shown only to illustrate how similar (or dissimilar) the training and test curves are. Where the two curves are close, the threshold learned on the training data transfers well, and where they differ, the transferred threshold can lose a small amount of accuracy, as reflected in the small number of negative entries in Table~\ref{tab:RI_Cost_proposed_test} of the main paper.

\subsection{Practical Utility: Training Data Unavailable}
\label{App_Sec:Result_ZS}

This subsection presents the zero-shot setting, in which no labeled data is available to tune the threshold, so a fixed rule must be chosen in advance. We evaluate four such rules: a fixed probability threshold of $0.6$, model-specific thresholds, an output-class-based threshold, and a margin gap \% threshold. Since the margin gap (the difference between the top two token probabilities) and the top-token confidence showed similar trends as the threshold varied (Fig.~\ref{fig:conf_vs_marg}), we do not repeat the margin gap itself here. Instead, we examine a related but different metric, the margin gap \%, which normalizes the gap by the second-highest probability. For each rule, we report the performance relative to text-only input together with the

\paragraph{Fixed Threshold based performance}

\begin{figure}
\centering
    \includegraphics[width=0.9\linewidth]{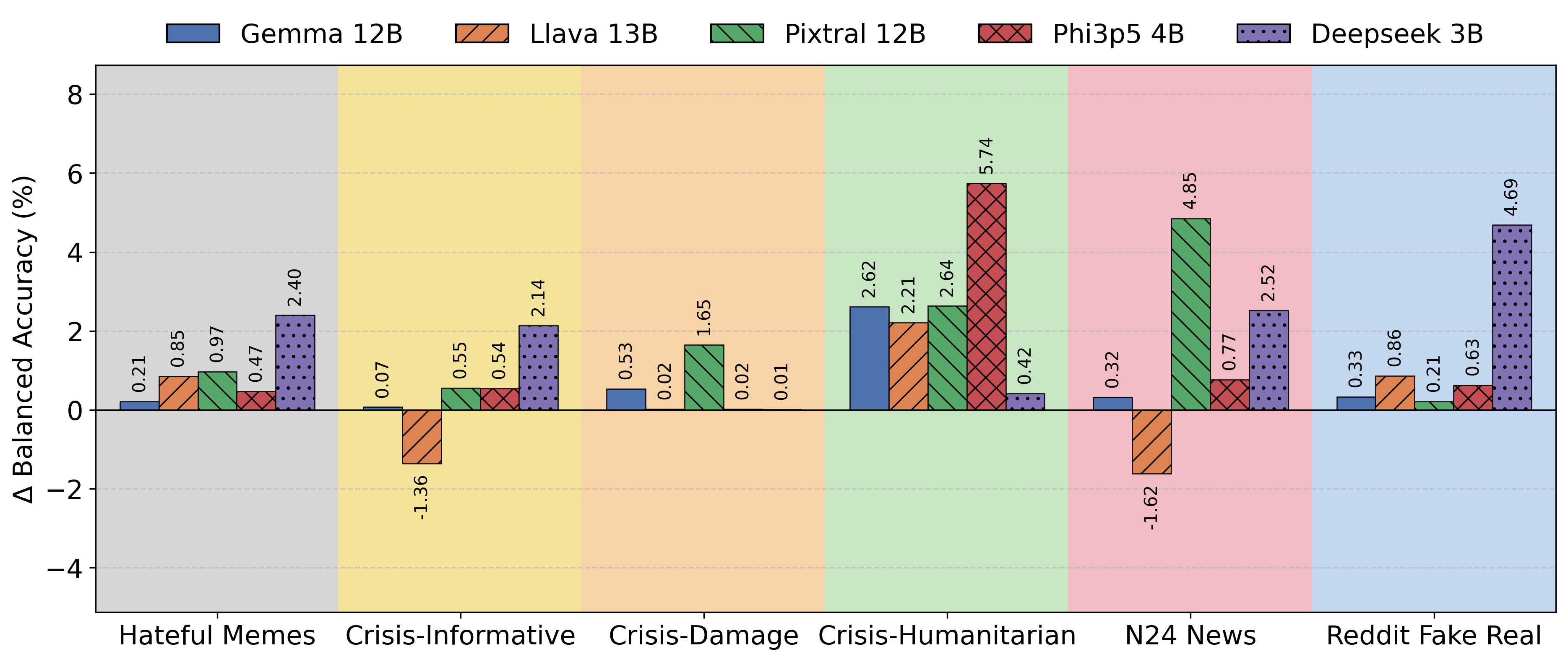}
    \caption{Performance Improvement from Text Only to fixed 0.6 threshold  decision making. In most cases we see a positive value indicating (zero-shot) threshold can help improving the performance.}
    \label{fig:perf_text_onl_to_thrsp6}
\end{figure}

\begin{wraptable}{r}{0.5\linewidth}
\centering
\vspace{-15pt}
\caption{Cost (factor) of the fixed threshold of $0.6$ w.r.t.\ text-only input. A value of 2 means twice the text-only cost; a value of 1 means no additional cost. Values between 1.2 and 1.5 are shaded \colorbox{red!10}{light red}, and values above 1.5 are shaded \colorbox{red!25}{red}.}
\label{tab:cost_text_to_thr06}
\footnotesize
\begin{tabular}{p{1.1cm} *{5}{C{0.9cm}}}
\toprule
\;\;\;$\backslash$Model  Dataset & Gemma 12B & Llava 13B & Pixtral 12B & Phi3.5 4B & Deepseek 3B \\
\midrule
Hateful Memes        & 1.02 & 1.16 & \cellcolor{red!10}1.36 & 1.11 & \cellcolor{red!25}1.71 \\
Crisis-Informative   & 1.03 & 1.17 & \cellcolor{red!25}1.95 & 1.15 & \cellcolor{red!25}1.95 \\
Crisis-Damage        & 1.11 & \cellcolor{red!10}1.22 & \cellcolor{red!25}5.59 & 0.97 & 0.98 \\
Crisis-Humanitarian  & 1.13 & \cellcolor{red!10}1.28 & \cellcolor{red!10}1.47 & \cellcolor{red!25}2.20 & \cellcolor{red!10}1.36 \\
N24 News             & 1.04 & 1.07 & \cellcolor{red!25}1.54 & 1.19 & \cellcolor{red!25}1.52 \\
Reddit Fake Real     & 1.11 & \cellcolor{red!10}1.45 & \cellcolor{red!10}1.42 & \cellcolor{red!10}1.33 & \cellcolor{red!10}1.43 \\
\bottomrule
\end{tabular}
\end{wraptable}
We start with the simplest instantiation of our framework: a single confidence threshold of $0.6$ applied uniformly across all models and datasets. We accept the text-only prediction whenever its top-token probability is at least $0.6$, and fall back to text+image otherwise. Fig.~\ref{fig:perf_text_onl_to_thrsp6} reports the relative performance gain over the \emph{text-only} baseline. Thresholding improves performance in 28 of the 30 model-dataset combinations, e.g., by 0.42--5.74\% on Crisis-Humanitarian across all five models. The two negative cases are both Llava, on Crisis-Informative ($-1.36\%$) and N24 News ($-1.62\%$), where adding the image naively hurts performance by $-12.39\%$ and $-8.71\%$ (Fig.~\ref{fig:perf_text_onl_to_both}); thresholding shrinks these losses by almost an order of magnitude, since only a subset of samples is escalated to the image.

Table~\ref{tab:cost_text_to_thr06} reports the cost of these gains relative to text-only inference, which is the cost added by the samples escalated to text+image. The cost stays within $1.5\times$ the text-only cost in 23 of the 30 combinations, and within $1.2\times$ in 14; Gemma is the cheapest, between $1.02\times$ and $1.13\times$ on every dataset. A few combinations are substantially costlier, such as Pixtral on Crisis-Damage ($5.59\times$) and Phi3.5 on Crisis-Humanitarian ($2.20\times$), since low confidence on text-only input sends many of their samples to the image. \emph{This is the central benefit of thresholding:} even a single untuned threshold improves on text-only performance in most cases at a modest cost, and in the worst cases it keeps performance close to the safer text-only baseline.

\paragraph{Model Based Thresholding}

\begin{table}[t]
\centering
\begin{minipage}{0.48\textwidth}
\caption{Improvement in balanced accuracy (percentage points) from using a model-specific threshold instead of the fixed threshold of $0.6$. On an average model based threshold yielded better results, but varies from dataset to dataset. Positive values are shaded \colorbox{green!15}{light green} and negative values \colorbox{orange!20}{light orange}.}
\label{tab:perf_fix_th_to_model}
\footnotesize
\begin{tabular}{p{1.1cm} *{5}{C{0.9cm}}}
\toprule
\;\;\;$\backslash$Model  Dataset & Gemma 12B & Llava 13B & Pixtral 12B & Phi3.5 4B & Deepseek 3B \\
\midrule
Hateful Memes        & \cellcolor{green!15}1.56  & \cellcolor{green!15}1.00  & \cellcolor{green!15}3.70  & \cellcolor{green!15}0.71  & \cellcolor{green!15}0.69 \\
Crisis-Informative   & \cellcolor{orange!20}-0.77 & \cellcolor{orange!20}-1.40 & \cellcolor{orange!20}-0.74 & \cellcolor{green!15}0.18 & 
\cellcolor{green!15}0.85 \\
Crisis-Damage        & \cellcolor{orange!20}-1.78 & \cellcolor{green!15}0.15  & \cellcolor{green!15}1.50  & \cellcolor{green!15}0.08  & 0.00 \\
Crisis-Humanitarian  & \cellcolor{green!15}7.04  & \cellcolor{orange!20}-0.42 & \cellcolor{green!15}6.01  & \cellcolor{orange!20}-0.56 & \cellcolor{orange!20}-0.59 \\
N24 News             & \cellcolor{orange!20}-1.47 & \cellcolor{orange!20}-0.29 & \cellcolor{orange!20}-1.96 & \cellcolor{green!15}0.26  & \cellcolor{green!15}0.26 \\
Reddit Fake Real     & \cellcolor{green!15}0.33  & \cellcolor{green!15}1.20  & \cellcolor{green!15}0.71  & \cellcolor{green!15}0.97  & \cellcolor{green!15}1.23 \\
\bottomrule
\end{tabular}
    \end{minipage}
    \hfill
    \begin{minipage}{0.48\textwidth}
\caption{Cost (factor) of model specific threshold w.r.t. fixed threshold value of 0.6. Values show the scaling factor, so a value of 2 means twice the cost. Values having a scaling factor between 2 to 3 is shaded as \colorbox{red!8}{very light red}, and for values more than 3, those are shaded as \colorbox{red!20}{light red}.}
\label{tab:cost_fix_thr_to_model}
\footnotesize
\begin{tabular}{p{1.1cm} *{5}{C{0.9cm}}}
\toprule
\;\;\;$\backslash$Model  Dataset  & Gemma & Llava & Pixtral & Phi3.5 & Deepseek \\
\midrule
Hateful Memes        & 1.33 & 1.24 & \cellcolor{red!8}2.93 & 1.20 & 1.20 \\
Crisis-Informative   & 1.57 & 1.23 & \cellcolor{red!20}3.20 & 1.21 & 1.34 \\
Crisis-Damage        & \cellcolor{red!8}2.75 & 1.20 & 1.20 & 1.12 & 1.47 \\
Crisis-Humanitarian  & \cellcolor{red!8}2.84 & 1.18 & \cellcolor{red!8}2.26 & 1.09 & 1.09 \\
N24 News             & 1.66 & 1.10 & 1.55 & 1.21 & 1.06 \\
Reddit Fake Real     & \cellcolor{red!8}2.48 & 1.39 & \cellcolor{red!8}2.28 & 1.27 & 1.28 \\
\bottomrule
\end{tabular}
\end{minipage}    
\end{table}

The fixed threshold of 0.6 used above is dataset- and model-agnostic; we next ask whether tuning the threshold per model can do better. For each model, we sweep the threshold across all six datasets and select the one that maximizes the aggregate performance gain relative to the fixed-0.6 baseline (Table ~\ref{tab:perf_fix_th_to_model}), yielding 0.9 for Gemma and Pixtral, and 0.7
for Llava, Phi3.5, and Deepseek -- i.e., these models must be more confident on text-only input before the prediction is accepted. Aggregated across datasets, this gives a positive net gain for every model, most notably Pixtral (9.22) and Gemma (4.92). However, the aggregate masks considerable per-dataset variation: e.g., Crisis-Informative is negative for Gemma, Llava, and Pixtral, and N24 News is negative for Gemma, Llava, and Pixtral. The threshold that is best \emph{on average} for a model is thus not necessarily best -- and can hurt -- on any individual dataset, and since it is selected using the very datasets we evaluate on, there is no guarantee it would generalize to an unseen one.
This gain also comes at a cost (Table~\ref{tab:cost_fix_thr_to_model}): since the selected thresholds are higher than 0.6, more samples escalate to the full modality input, and the cost is up to $3.2\times$ that of the fixed-0.6 threshold (Pixtral on Crisis-Informative), exceeding $2\times$ in several cases. This increase is not always justified by a performance gain -- for Llava on Crisis-Humanitarian, cost rises by 18\% while performance \emph{drops} by 0.42 points -- showing that a threshold tuned for average behavior can be simultaneously more expensive and less accurate on a specific dataset.

\paragraph{Output Class based Thresholding}

\begin{table}[t]
\centering
\begin{minipage}{0.48\textwidth}
\caption{Improvement in balanced accuracy (percentage points) from using a 1.2/N threshold  instead of the fixed threshold of $0.6$. Positive values are shaded \colorbox{green!15}{light green} and negative values \colorbox{orange!20}{light orange}.}
\label{tab:1p2_by_N_to_p6_thrs_perf}
\footnotesize
\begin{tabular}{p{1.1cm} *{5}{C{0.9cm}}}
\toprule
\;\;\;$\backslash$Model  Dataset & Gemma 12B & Llava 13B & Pixtral 12B & Phi3.5 4B & Deepseek 3B \\
\midrule
Hateful Memes        & 0.00 & 0.00 & 0.00 & 0.00 & 0.00 \\
Crisis-Informative   & 0.00 & 0.00 & 0.00 & 0.00 & 0.00 \\
Crisis-Damage        & \cellcolor{orange!20}-0.53 & \cellcolor{green!15}0.21 & \cellcolor{orange!20}-0.60 & \cellcolor{green!15}0.00 & 0.00 \\
Crisis-Humanitarian  & \cellcolor{orange!20}-2.62 & \cellcolor{orange!20}-2.20 & \cellcolor{orange!20}-2.65 & \cellcolor{orange!20}-5.73 & \cellcolor{orange!20}-0.41 \\
N24 News             & \cellcolor{orange!20}-0.31 & \cellcolor{green!15}1.62 & \cellcolor{orange!20}-4.84 & \cellcolor{orange!20}-0.77 & \cellcolor{orange!20}-2.51 \\
Reddit Fake Real     & 0.00 & 0.00 & 0.00 & 0.00 & 0.00 \\
\bottomrule
\end{tabular}
    \end{minipage}
    \hfill
    \begin{minipage}{0.48\textwidth}
\caption{Cost (factor) of $1.2/N$ threshold w.r.t. fixed threshold value of 0.6. Values show the scaling factor, so a value of 2 means twice the cost. Values having a scaling factor less than 1 are shaded as \colorbox{blue!15}{light blue}.}
\label{tab:1p2_by_N_to_p6_thrs_cost}
\footnotesize
\begin{tabular}{p{1.1cm} *{5}{C{0.9cm}}}
\toprule
\;\;\;$\backslash$Model  Dataset  & Gemma & Llava & Pixtral & Phi3.5 & Deepseek \\
\midrule
Hateful Memes        & 1.00 & 1.00 & 1.00 & 1.00 & 1.00 \\
Crisis-Informative   & 1.00 & 1.00 & 1.00 & 1.00 & 1.00 \\
Crisis-Damage        & \cellcolor{blue!15}0.75 & \cellcolor{blue!15}0.57 & \cellcolor{blue!15}0.12 & \cellcolor{blue!15}0.84 & \cellcolor{blue!15}0.97 \\
Crisis-Humanitarian  & \cellcolor{blue!15}0.64 & \cellcolor{blue!15}0.39 & \cellcolor{blue!15}0.31 & \cellcolor{blue!15}0.16 & \cellcolor{blue!15}0.25 \\
N24 News             & \cellcolor{blue!15}0.83 & \cellcolor{blue!15}0.77 & \cellcolor{blue!15}0.25 & \cellcolor{blue!15}0.62 & \cellcolor{blue!15}0.31 \\
Reddit Fake Real     & 1.00 & 1.00 & 1.00 & 1.00 & 1.00 \\
\bottomrule
\end{tabular}
\end{minipage}    
\end{table}

Both the fixed and model-based thresholds studied so far are constants, independent of how many classes a task has. We next consider a class-count-dependent threshold of the form $1.2/N$, where $N$ is the number of output classes, and compare it against the fixed threshold of $0.6$ (Tables~\ref{tab:1p2_by_N_to_p6_thrs_perf} and~\ref{tab:1p2_by_N_to_p6_thrs_cost}). Since $1.2/N=0.6$ exactly when $N=2$, the two thresholds coincide on the binary-classification datasets -- Hateful Memes, Crisis-Informative, and Reddit Fake/Real -- which show no change in either performance or cost, as expected. The comparison is therefore only meaningful for datasets with more than two classes: Crisis-Damage, Crisis-Humanitarian, and N24 News, where $1.2/N$ is substantially lower than $0.6$ and escalates far fewer samples to the image modality.
On these datasets, the lower threshold reduces cost considerably -- by $36$--$84\%$ on Crisis-Humanitarian, by $17$--$75\%$ on N24 News, and by up to $88\%$ on Crisis-Damage (Pixtral) -- at the price of a performance drop, most pronounced on Crisis-Humanitarian ($-0.41$ to $-5.73$ points) and more mixed on Crisis-Damage and N24 News, where Llava even shows a small \emph{gain}. Crucially, the performance loss is generally modest relative to the size of the cost saving: e.g., for Deepseek on Crisis-Humanitarian, a 75\% cost reduction costs only $0.41$ points of performance. This asymmetry -- large cost savings against a comparatively small and dataset-dependent performance cost -- suggests that a single constant threshold, whether fixed or model-tuned, leaves useful cost savings on the table. This motivates a variable threshold policy that can be set using data from the target domain, as discussed in the training-data-available setting of the main paper.

\paragraph{Margin based Thresholding}

\begin{table}[t]
\centering
\begin{minipage}{0.48\textwidth}
\caption{Improvement in balanced accuracy (percentage points) from using a 20\% margin gap \% based threshold instead of the fixed threshold of $0.6$. Values below $-1$ are shaded \colorbox{red!15}{light red}, and values below $-3$ are shaded \colorbox{red!35}{red}.}
\label{tab:top2_gap_to_p6_thrs_perf}
\footnotesize
\begin{tabular}{p{1.1cm} *{5}{C{0.9cm}}}
\toprule
\;\;\;$\backslash$Model  Dataset & Gemma 12B & Llava 13B & Pixtral 12B & Phi3.5 4B & Deepseek 3B \\
\midrule
Hateful Memes        & -0.17 & -0.58 & -0.54 & -0.21 & \cellcolor{red!15}-1.10 \\
Crisis-Informative   & -0.04 & 0.89 & -0.57 & -0.26 & -0.99 \\
Crisis-Damage        & 0.04 & 0.33 & -0.49 & -0.07 & 0.00 \\
Crisis-Humanitarian  & \cellcolor{red!15}-1.97 & \cellcolor{red!15}-1.09 & \cellcolor{red!15}-2.01 & \cellcolor{red!35}-3.67 & 0.55 \\
N24 News             & -0.17 & 1.37 & \cellcolor{red!35}-3.63 & -0.36 & \cellcolor{red!15}-1.62 \\
Reddit Fake Real     & -0.31 & -0.39 & -0.23 & -0.47 & \cellcolor{red!15}-2.69 \\

\bottomrule
\end{tabular}
    \end{minipage}
    \hfill
    \begin{minipage}{0.48\textwidth}
\caption{Cost (factor) of 20\% margin gap \% based threshold w.r.t. fixed threshold value of 0.6. Values show the scaling factor, so a value of 2 means twice the cost. Values between 0.7 and 0.9 are shaded as \colorbox{blue!8}{very light blue}, and values of 0.7 or less are shaded as \colorbox{blue!20}{light blue}.}
\label{tab:top2_gap_to_p6_thrs_cost}
\footnotesize
\begin{tabular}{p{1.1cm} *{5}{C{0.9cm}}}
\toprule
\;\;\;$\backslash$Model  Dataset  & Gemma & Llava & Pixtral & Phi3.5 & Deepseek \\
\midrule
Hateful Memes        & 0.98 & \cellcolor{blue!8}0.86 & \cellcolor{blue!8}0.74 & \cellcolor{blue!8}0.86 & \cellcolor{blue!20}0.69 \\
Crisis-Informative   & 0.98 & \cellcolor{blue!8}0.85 & \cellcolor{blue!20}0.65 & \cellcolor{blue!8}0.86 & \cellcolor{blue!20}0.64 \\
Crisis-Damage        & \cellcolor{blue!8}0.82 & \cellcolor{blue!20}0.64 & \cellcolor{blue!20}0.31 & \cellcolor{blue!8}0.90 & 0.97 \\
Crisis-Humanitarian  & \cellcolor{blue!8}0.73 & \cellcolor{blue!20}0.50 & \cellcolor{blue!20}0.48 & \cellcolor{blue!20}0.35 & \cellcolor{blue!20}0.34 \\
N24 News             & \cellcolor{blue!8}0.86 & \cellcolor{blue!8}0.81 & \cellcolor{blue!20}0.38 & \cellcolor{blue!8}0.72 & \cellcolor{blue!20}0.48 \\
Reddit Fake Real     & \cellcolor{blue!8}0.89 & \cellcolor{blue!8}0.72 & \cellcolor{blue!8}0.73 & \cellcolor{blue!8}0.83 & \cellcolor{blue!20}0.64 \\
\bottomrule
\end{tabular}
\end{minipage}    
\end{table}

As observed in Section~\ref{sec_prob_dist}, model confidence on the next-token distribution varies considerably across datasets and models. Rather than thresholding on the top-token probability alone, we can also look at the gap between the top two token probabilities (\emph{margin based thresholding}): if the model is confident, the second-highest probability should be much smaller than the highest. We define the margin gap \% as $(p_1 - p_2)/p_2 \times 100$, where $p_1$ and $p_2$ are the highest and second-highest token probabilities, and accept the text-only prediction when it is at least the threshold. We report results for a $20\%$ margin gap \% (i.e., $p_1 \geq 1.2\,p_2$), compared against the fixed 0.6 threshold (Tables~\ref{tab:top2_gap_to_p6_thrs_perf} and~\ref{tab:top2_gap_to_p6_thrs_cost}). We also checked other values of the margin gap \%; among these, $20\%$ adds very minimal cost while showing  improvement over text-only input, which is why we adopt it as the ZS-threshold comparison done in the following section.

The cost savings are substantial and consistent: across all 30 model-dataset combinations, the 20\% margin gap \% threshold costs less than the fixed 0.6 threshold (Table~\ref{tab:top2_gap_to_p6_thrs_cost}), in many cases dramatically. On Crisis-Humanitarian, four of the five models cost only $0.34$--$0.50\times$ that of the fixed threshold, i.e., two to three times cheaper, and Pixtral costs just $0.31\times$ on Crisis-Damage and $0.38\times$ on N24 News. Performance, in contrast, is only marginally affected: $21$ of the $30$ differences lie within one percentage point of the fixed-threshold baseline, and only four cases (Phi3.5 and Pixtral on Crisis-Humanitarian, Pixtral on N24 News, and Deepseek on Reddit Fake/Real) drop by more than two points. A few combinations even show an \emph{improvement} over the fixed threshold (e.g., Llava on Crisis-Informative and N24 News, Deepseek on Crisis-Humanitarian). Taken together, margin based thresholding offers a similarly favorable trade-off to the class-count-based threshold of the previous paragraph -- large, broad-based cost reductions at a comparatively small performance cost -- suggesting that the \emph{shape} of the probability distribution, not just its peak value, carries useful information for the modality-selection decision.

\begin{figure}
    \centering
    \begin{minipage}{0.48\textwidth}
        \centering
        \includegraphics[width=\linewidth]{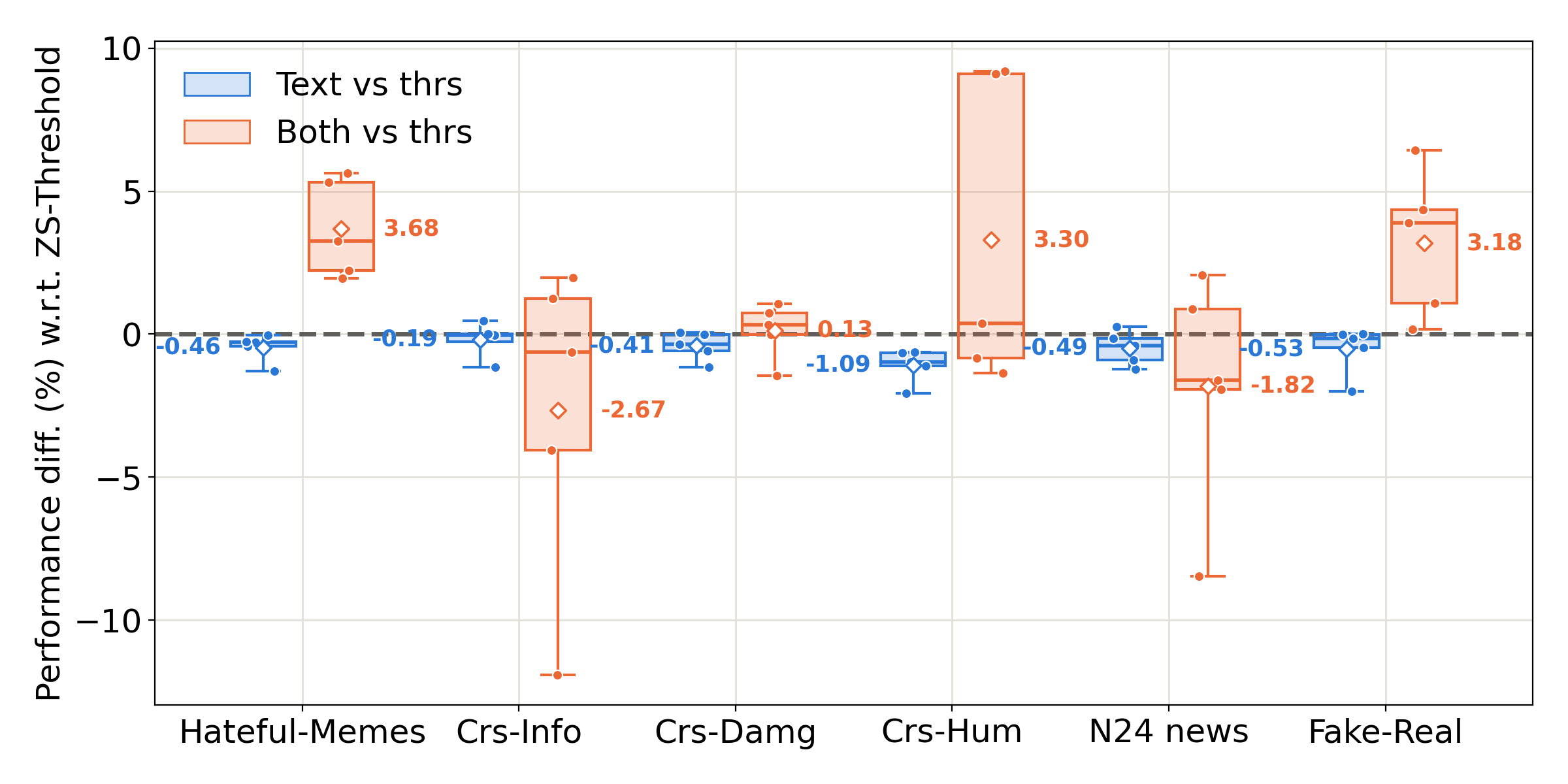}
        \caption{Performance of text-only and text+image input relative to the ZS-threshold (margin gap \% of $20\%$), shown as the horizontal reference line. Positive values mean the compared input outperforms the ZS-threshold.}
        \label{fig:ZS_comparison}
    \end{minipage}
    \hfill
    \begin{minipage}{0.48\textwidth}
        \centering
        \includegraphics[width=\linewidth]{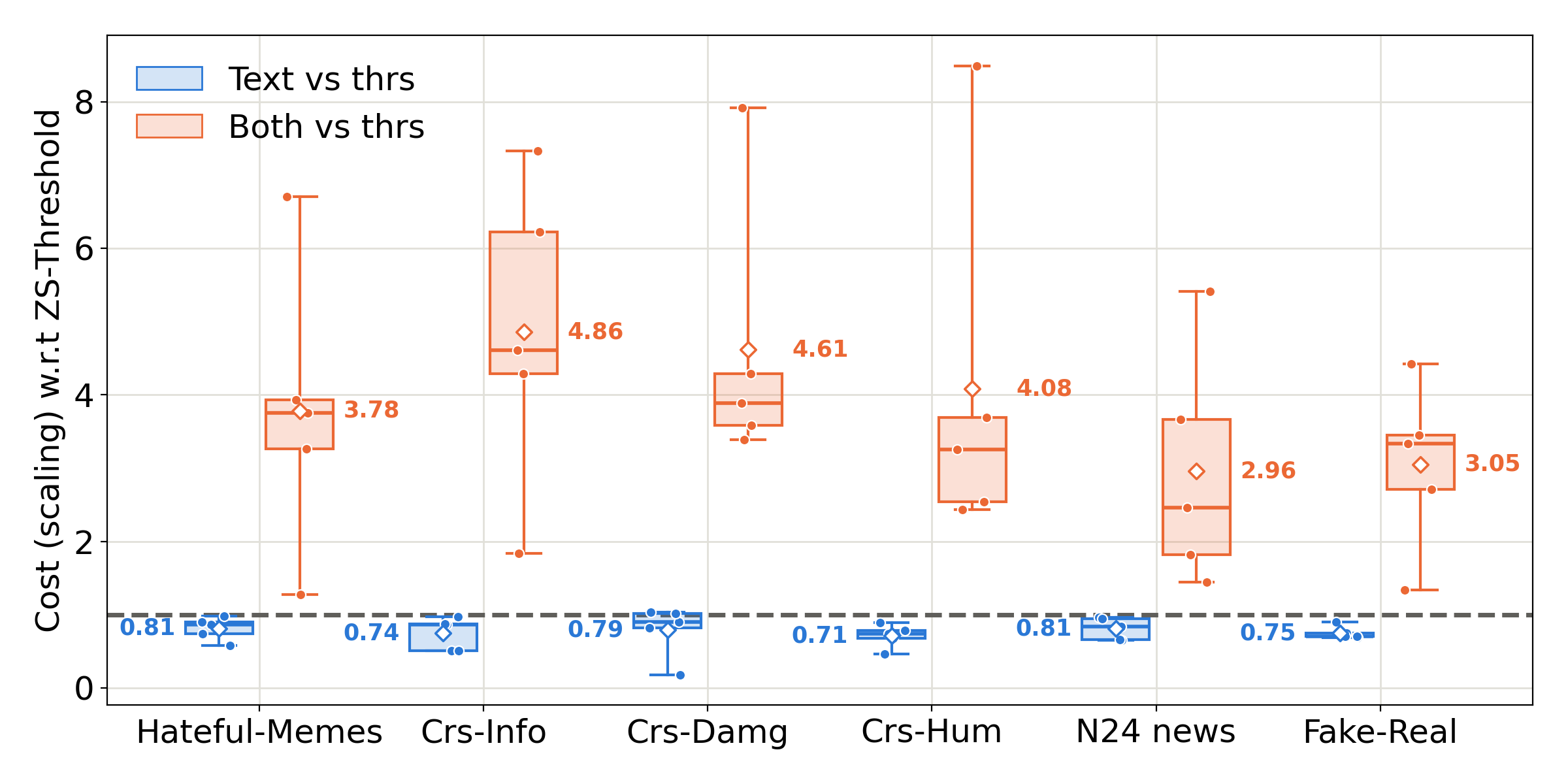}
        \caption{Cost of text-only and text+image input relative to the ZS-threshold, shown as a scaling factor. A value of 2 means twice the cost of the ZS-threshold.}
        \label{fig:ZS_cost_comparison}
    \end{minipage}
\end{figure}

\subsection{Overall Comparison with the ZS-Threshold}
\label{appndx:zs_overall}

The zero-shot rules above each trade performance against cost differently, and none of them approaches the performance of an optimally tuned threshold. We therefore favor a rule that improves on text-only performance at a cost close to that of text-only input. The margin gap \% threshold of $20\%$ gives this trade-off, and we adopt it as our ad-hoc zero-shot threshold, denoted \emph{ZS-threshold}. Here, we compare it against the two non-adaptive baselines, text-only input and text+image input, in terms of both performance (Fig.~\ref{fig:ZS_comparison}) and cost (Fig.~\ref{fig:ZS_cost_comparison}). In both figures, the ZS-threshold is the horizontal reference line. Performance values above (below) the line mean the compared input is better (worse) than the ZS-threshold, and cost is shown as a scaling factor relative to the ZS-threshold.

\paragraph{Versus text-only input.} The ZS-threshold improves on text-only performance in nearly all model-dataset combinations, at only a small additional cost, since only the low-margin samples are escalated to the image. The gain is largest on datasets where the image carries information the text lacks. It is smallest where text alone is already sufficient, in which case the ZS-threshold rarely escalates and its cost stays close to that of text-only input.

\paragraph{Versus text+image input.} Compared with always using both modalities, the ZS-threshold is substantially cheaper: text+image input costs roughly $2.5$--$10\times$ as much. Its performance matches or even exceeds text+image input on datasets where the image adds little, such as Crisis-Informative and N24 News, because it avoids the cases where adding the image hurts the answer. On datasets where the image contributes most, such as Hateful Memes and Crisis-Humanitarian, it falls short of text+image input, since it escalates only a subset of samples; this is the price of the lower cost.

\paragraph{Takeaway.} The ZS-threshold sits between the two baselines: its cost is close to text-only, and its performance is above text-only, improving balanced accuracy by more than $0.5\%$ on average across datasets. Since it requires no labeled data, it captures part of the benefit of using the image selectively without any target-domain data.

\end{document}